\pdfoutput=1

\documentclass[10pt,twocolumn,letterpaper]{article}

\usepackage[pagenumbers]{cvpr} % To force page numbers, e.g. for an arXiv version

\usepackage{tabularx}
\usepackage{multirow}

\usepackage{algorithm}
\usepackage[noend]{algpseudocode}

\definecolor{cvprblue}{rgb}{0.21,0.49,0.74}
\usepackage[pagebackref,breaklinks,colorlinks,allcolors=cvprblue]{hyperref}

\def\confName{CVPR}
\def\confYear{2027}

\title{Bri4Dge: Bridging Agent Reasoning with World Model Prediction \\through 4D Point Steering}

\author{
Howard Ji$^{1*}$ \quad
Yang Zheng$^{1*}$ \quad
Chongkai Gao$^{2*}$ \quad
Boyang Deng$^{1}$\\[2pt]
Yining Hong$^{1}$ \quad
Gordon Wetzstein$^{1}$ \quad
Leonidas Guibas$^{1}$\\[4pt]
$^{1}$Stanford University \qquad $^{2}$National University of Singapore\\[2pt]
{\small $^{*}$Equal contribution}
}

\begin{document}
\maketitle
\begin{abstract}
Video world models predict the consequences of robot actions, but their predictions are difficult to inspect and correct through pixels alone.
We present a world model that exposes its predicted future as metric 3D point trajectories over time, \ie \emph{4D points}, providing an editable geometric plan.
The model jointly generates video and point trajectories using a pretrained video diffusion transformer and decodes robot actions solely from the point latent.
A vision-language agent inspects the generated trajectories alongside current observations, identifies anticipated task failures, and edits the relevant points. 
The world model then regenerates video and point trajectories from the edited plan and decodes actions from the regenerated point latent. This connects geometric corrections to both future prediction and action generation.
In simulation, agent steering increases average success from 20.8\% to 47.5\% on four FurnitureBench assembly tasks and from 7.7\% to 27.4\% on RoboCasa365 composite tasks.
These results show that an explicit metric plan lets agent reasoning correct anticipated failures before execution, with the largest gains on long tasks whose later steps depend on earlier ones.
Project page: \url{https://lol-png.github.io/bri4dge/}.

\end{abstract}    
\section{Introduction}
\label{sec:intro}

\begin{figure}[!ht]
  \centering
  \includegraphics[width=\linewidth]{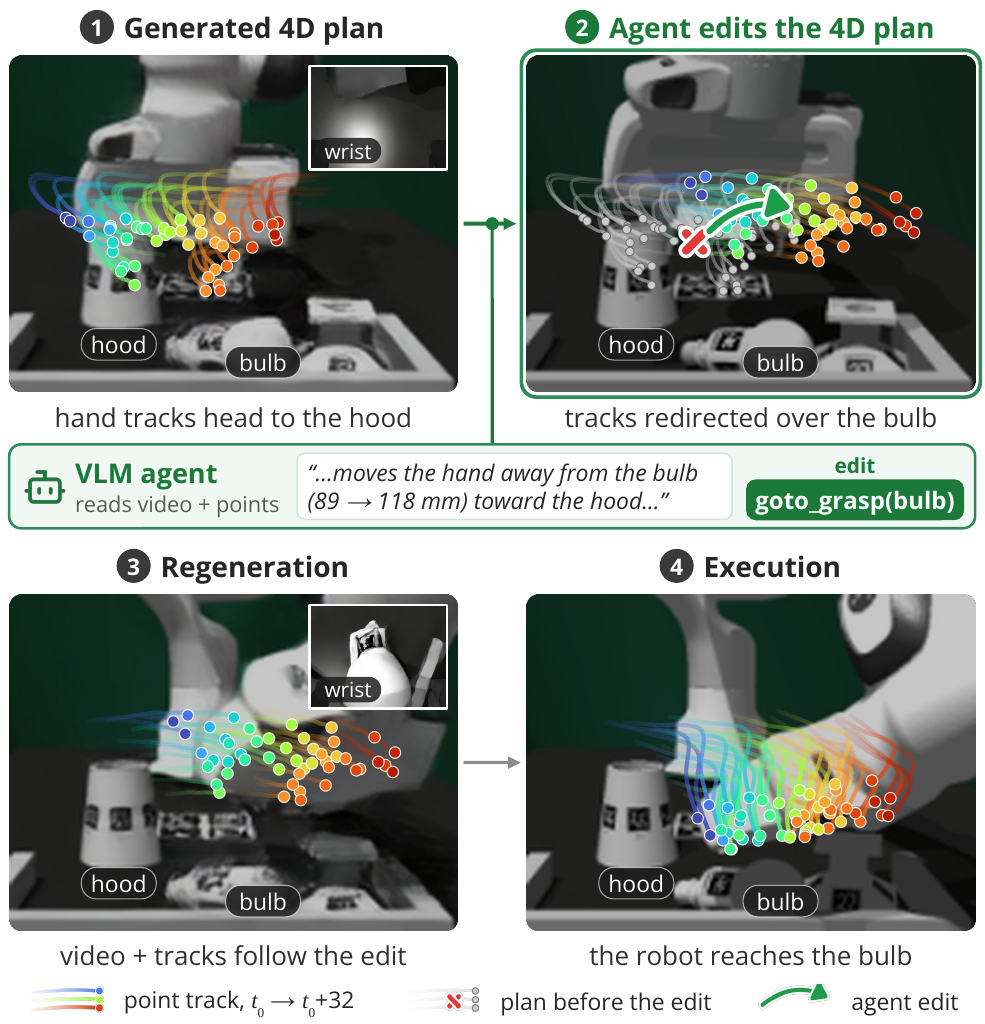}
  \caption{\textbf{Steering a world model through its 4D points.}
  (1) From the current observation, the world model generates the future video together with a metric 4D plan, shown as the tracks of points on the hand from $t_0$ to $t_0{+}32$; here the hand heads to the hood.
  (2) A VLM agent reads the generated video and points, finds that the hand moves away from the bulb it should grasp, and edits the tracks so that they lead over the bulb.
  (3) The world model regenerates the video and the tracks from the edited plan.
  (4) The robot executes the corrected plan and reaches the bulb.}
  \label{fig:teaser}
\end{figure}
Predicting the consequences of actions allows a robot to reason about its behavior before acting, motivating the use of world models for robotic planning and control~\cite{du2023unipi,kim2026cosmospolicy}. We consider how these predictions can support identifying and correcting impending task failures before execution. In assembly, for example, a small alignment error can cause a part to miss its socket and prevent subsequent steps from succeeding. Inspecting the predicted interaction and revising the plan offers an opportunity to avoid such failures and improve task completion.

Video world models generate visual plans from which actions can be recovered~\cite{du2023unipi}, or jointly predict future video and robot actions~\cite{kim2026cosmospolicy,bi2025motus,li2026lingbotva,yuan2026fastwam}. However, a plausible-looking prediction need not describe a successful interaction. Visual realism is an unreliable indicator of physical understanding~\cite{motamed2025physicsiq}. Assessing and correcting these predictions requires more than recognizing a failure in an image. An agent may need to determine how far a part will miss its socket and specify how its trajectory should change. Pixel predictions do not directly expose these metric relationships, while robot actions describe commands rather than their effects on manipulated objects. The challenge is to make predicted scene motion measurable and editable, and to translate those edits into robot actions.

We introduce metric 4D points---3D trajectories of observed scene points over time---as an editable geometric plan for robot control. These trajectories describe how the robot and surrounding objects are predicted to move in a common metric frame. They expose relative positions, alignment, and the timing of interactions, allowing an agent to assess whether a planned motion meets the spatial requirements of a task. We encode point motion in spatially localized tokens and combine them with temporally aligned video latents in a pretrained video diffusion transformer, which jointly predicts video and point trajectories in the robot's world frame. The localized representation allows an agent to revise selected trajectories through their corresponding point tokens. We train the model for both future prediction and completion from partial or complete point plans. At inference, a vision-language agent examines the predicted geometry alongside current observations and edits the plan to correct anticipated failures, as illustrated in \cref{fig:teaser}. Such a correction may address one part of an interaction without specifying all the motion needed to carry it out. The world model refines the edited plan in the context of the observed scene and regenerates the video, using its learned dynamics to update the predicted future around the correction. Robot actions are then decoded exclusively from the resulting point latent. The agent thus specifies geometric revisions, while the world model supplies the refined motion plan used for action generation. The contribution lies in coupling these capabilities through one representation, so that predicted geometry can be inspected, edited, and refined before it is decoded into robot commands.

We evaluate our approach on four simulated FurnitureBench assembly tasks~\cite{heo2023furniturebench} and household manipulation in RoboCasa365~\cite{nasiriany2026robocasa365,nasiriany2024robocasa}. Agent steering increases average success on FurnitureBench from 20.8\% to 47.5\% and success on RoboCasa365 composite tasks from 7.7\% to 27.4\%. On two assembly tasks, editing point trajectories yields higher success than selecting among sampled futures or correcting actions directly from video. Refining the edited plans with the world model further improves success over decoding them directly into actions. These results support using editable geometric predictions to connect agent reasoning with robot control.

In summary, our contributions are:
\begin{itemize}
  \item A world model that jointly generates future video and a metric 4D point latent, decodes robot actions solely from that latent, and supports both future prediction and completion conditioned on partial or complete point plans.
  \item An agent steering framework that uses geometric reasoning to inspect and edit predicted point trajectories, guiding subsequent future predictions and robot actions.
\end{itemize}
\begin{figure*}[t]
  \centering
  \includegraphics[width=\linewidth]{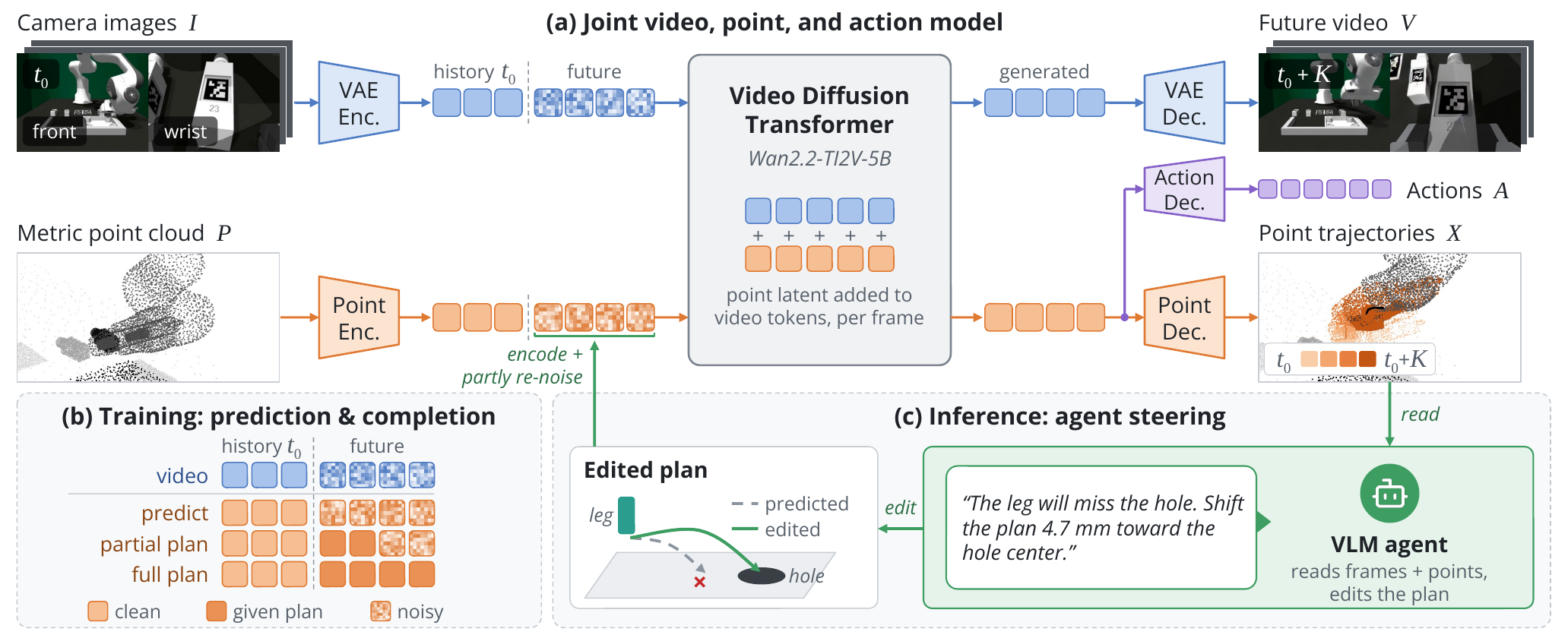}
  \vspace{-15pt}
  \caption{
  \textbf{Overview.} Camera images are encoded by the video VAE and the metric point trajectories by our point autoencoder (\cref{sec:method:points}).
  The point latent is added to the tokens of a pretrained video diffusion transformer, frame by frame (\cref{sec:method:model}).
  The model generates future video and point latents; the decoded points give metric 3D trajectories,
  and a point-only action decoder gives robot actions.
  During training, the future point latent is either generated or partly or fully given as a plan (\cref{sec:method:training}).
  At inference, an agent reads and edits the predicted points, and the model regenerates from the edited plan (\cref{sec:method:steering}).}
  \vspace{-15pt}
  \label{fig:method}
\end{figure*}
\section{Related Work}
\label{sec:related}

\paragraph{Video World Models for Robot Control.}
Video prediction supports robotic control by anticipating the outcomes of candidate actions, as in visual model-predictive control~\cite{finn2017visualforesight,ebert2018visualforesight}, and by providing controllable simulations~\cite{yang2024unisim,robbyant2026lingbotworld,gao2026dream}.
A related approach generates desired future observations and recovers the controls needed to reach them~\cite{du2023unipi,ko2023avdc,tian2025seer}, including streaming video-to-action systems and their mobile extensions~\cite{rhoda2026dva,rhoda2026mobile}.
Video-pretrained policies~\cite{wu2024gr1,cheang2024gr2} and joint diffusion models~\cite{guo2024pad,zhu2025uwm,li2025uva,shen2025videovla} further couple predictive learning with control.
Recent world action models generate future observations and actions within a common model~\cite{kim2026cosmospolicy,bi2025motus,ye2026dreamzero,wei2026xpace}, with developments in causal modeling and closed-loop execution~\cite{li2026lingbotva,robbyant2026lingbotva2,gao2026vla}.
Efficient variants bypass full video decoding~\cite{yuan2026fastwam,huang2026forewam}, while feature-space models plan through predicted visual representations~\cite{zhou2024dinowm,assran2025vjepa2}.
Optical flow and 2D tracks provide additional motion structure~\cite{chen2026flowwam,guan2026jopat}, although image-plane motion does not directly specify metric spatial relationships.
We expose predicted scene motion in metric coordinates for agent inspection and correction.

\paragraph{Geometric World Models.}
Geometric models predict rigid transformations of point clouds~\cite{byravan2017se3nets} and articulation flow for manipulation~\cite{eisner2022flowbot3d,gao2025flip}.
Image-plane tracks guide robot policies~\cite{bharadhwaj2024track2act,xu2024im2flow2act}, while 3D flow and point-track plans support transfer across embodiments~\cite{yuan2024generalflow,hung2026pointr}.
HAMSTER and 3D HAMSTER use VLM-predicted end-effector guidance in 2D and metric 3D, respectively~\cite{li2025hamster,hwang2026hamster3d}.
Prescribed trajectories can also guide video synthesis~\cite{chu2025wanmove,wang2025ati}.

Generative geometric models predict depth, normals, pointmaps, or reconstructed 4D scenes alongside visual appearance~\cite{zhu2025aether,zhen2025tesseract,chen20254dnex,guo2026xwam,wu2025spmem}.
PointWorld and PointCast learn point-based dynamics for model-predictive control~\cite{huang2026pointworld,ye2026pointcast}, while 3DFlowAction and Dream2Flow translate predicted or reconstructed 3D motion into actions~\cite{zhi20253dflowaction,dharmarajan2025dream2flow}.

PointAction jointly predicts RGB frames and dynamic 3D pointmaps, then decodes actions from the point dynamics~\cite{tong2026pointaction}.
VPM forecasts multi-view videos and persistent point trajectories; its control extension introduces action tokens that are denoised jointly with future video~\cite{jeon2026vpm}.
JAMB jointly denoises bimanual actions and future 3D tracks in a shared transformer~\cite{xiao2026jamb}.
UniFlowWAM couples visual features, actions, and 3D flow through modality experts, with flow available as a prediction target or condition~\cite{tian2026uniflowwam}.
Our model combines localized point tokens with video tokens and learns to complete supplied point plans. This lets an agent edit predicted trajectories and have the model regenerate video and geometry before decoding actions solely from the refined point latent.

\paragraph{Agent Verification and Generative Plan Correction.}
Vision-language judges score candidate plans or actions~\cite{du2023vlp,wu2025forewarn,kwok2025robomonkey}, while predicted values provide another means of selecting among generated futures~\cite{kim2026cosmospolicy}.
Generative Predictive Control uses an action-conditioned world model to rank and refine proposals from a frozen diffusion policy~\cite{qi2025gpc}.
Other approaches use foundation models to construct value maps or constraints for downstream planning~\cite{huang2023voxposer,huang2024rekep,pan2025omnimanip}.

Language-based feedback supports failure recovery~\cite{liu2023reflect,dai2024racer}, while World Action Agent lets agents preview and revise action proposals in a visual workspace before execution~\cite{zhang2026waa}.
MolmoAct exposes editable trajectory traces between perception and low-level action prediction~\cite{lee2025molmoact}.
Our agent edits predicted metric trajectories of robot and scene points. We refine these edits through partial re-noising and denoising, drawing on generative editing~\cite{meng2022sdedit} and related to trajectory inpainting in diffusion planning~\cite{janner2022diffuser}.
The revised scene motion guides regeneration of the future, with actions decoded from the refined geometric plan.
\section{Method}
\label{sec:method}

We introduce a world model that jointly generates future video and metric 4D point trajectories, with robot actions decoded exclusively from the point latent (\cref{sec:method:points,sec:method:model,sec:method:training}).
The predicted trajectories provide an explicit geometric interface through which a reasoning agent can inspect and revise the model's plan (\cref{sec:method:steering}).
Conditioned on these revisions, the model regenerates future video and point trajectories, from which the corresponding actions are decoded.
\Cref{fig:method} provides an overview.

\subsection{Setup}
\label{sec:method:setup}

At each control step $t$ the robot observes camera images $I_t$ from one or more cameras and a metric point cloud $P_t \in \mathbb{R}^{N \times 3}$
expressed in the robot's world frame.
The points carry no labels; points on the robot are obtained from its forward kinematics.
We call the current step $t_0$.
Given a short history of observations up to $t_0$, the model predicts, for the next $K$ steps,
the future video $V$, the trajectory of every point $X \in \mathbb{R}^{N \times K \times 3}$,
and the robot actions $A \in \mathbb{R}^{K \times D}$
(for each arm, end-effector translation and rotation changes and a gripper command).
Video and points are both organized in latent frames, each covering a fixed number of steps.

\subsection{Metric 4D point latent}
\label{sec:method:points}

\begin{figure}[t]
  \centering
  \includegraphics[width=\linewidth]{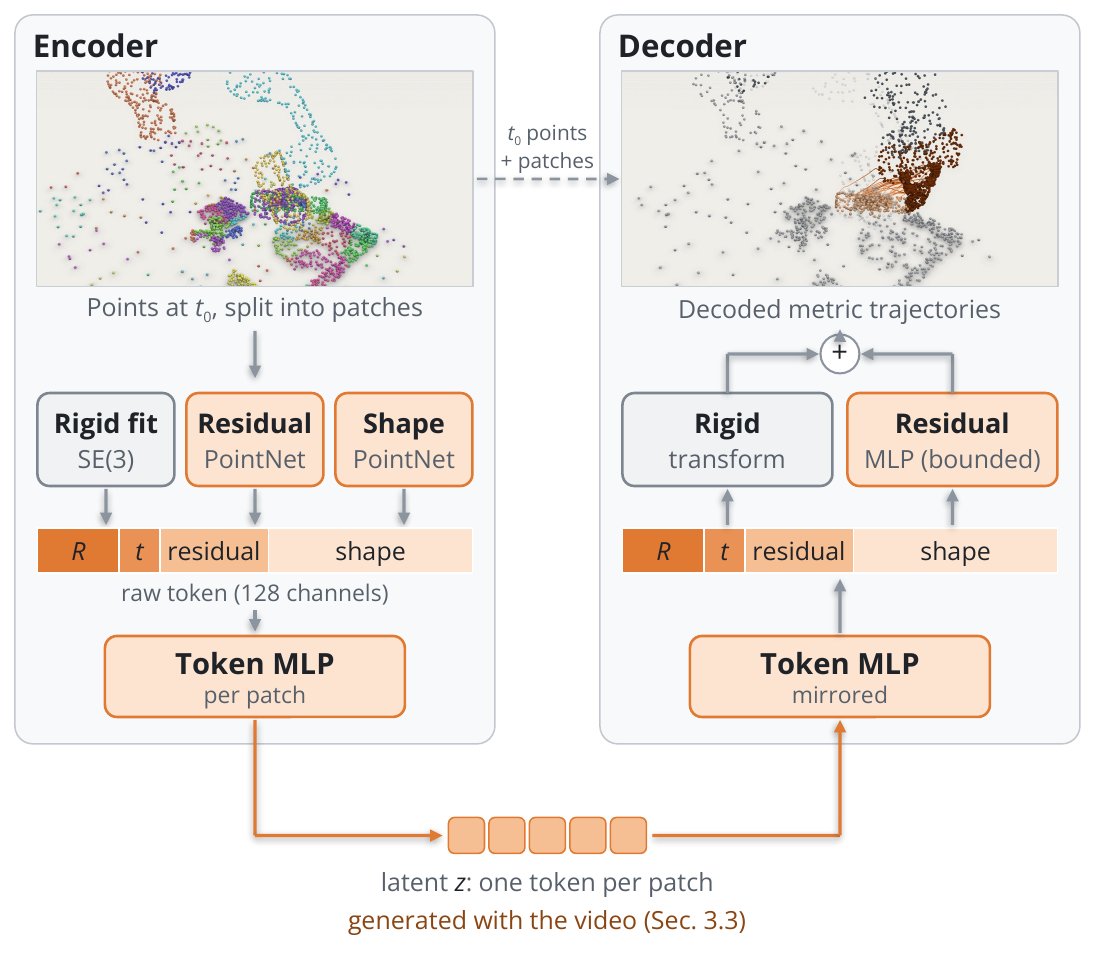}
  \vspace{-20pt}
  \caption{\textbf{Point autoencoder.}
  Per patch, the motion is fitted in closed form as a rigid transform, and PointNets~\cite{qi2017pointnet} encode the residual and the shape;
  a per-patch MLP maps this to the latent token. The decoder mirrors these steps.}
  \vspace{-20pt}
  \label{fig:latent}
\end{figure}

To support agentic reasoning, we need a point representation that a diffusion model can generate and that an agent can read and edit.
It should decode to metric positions, an edit to one part of the scene should not disturb the rest,
and its values should be well scaled so that noise in the latent produces small errors in the decoded points.

We represent a point trajectory by how groups of points move relative to the present.
At $t_0$ the scene is split into $M$ patches, each of which becomes a token (\cref{fig:latent}).
Patches are small near the robot's gripper and grow larger farther from it,
so a fixed number of tokens can cover spatially large and dense scenes while keeping fine detail where manipulation happens.
For every token $j$ and every future step, the encoder fits the rigid motion $T_{j,t} \in SE(3)$ that maps the token's points at $t_0$ to their positions at step $t$,
and two small PointNets~\cite{qi2017pointnet} summarize what the rigid motion does not explain and the token's shape in learned codes.
For each latent frame, these quantities form one raw token per patch.
A light per-token network maps each raw token to a normalized latent $z_{j,f} \in \mathbb{R}^{d}$, the representation the world model generates.

The decoder inverts this map token by token: it recovers each token's motion and moves the token's $t_0$ points accordingly,
\begin{equation}
  \hat{x}_i(t) = T_{j,t}\, x_i(t_0) + \delta_{i,t}, \qquad i \in \mathcal{S}_j,
  \label{eq:decode}
\end{equation}
where $\mathcal{S}_j$ is the set of points in token $j$ and $\delta_{i,t}$ is a bounded learned residual.
The decoder therefore outputs metric positions for every observed point.
We train the autoencoder end to end with a point-space reconstruction loss on clean latents and on latents perturbed by noise,
so that the decoded points degrade gracefully under the errors a generative model makes.

\subsection{Joint video, point, and action model}
\label{sec:method:model}

\paragraph{Stacked latent.}
We build on a pretrained video diffusion transformer, Wan2.2-TI2V-5B~\cite{wan2025wan}.
Its video VAE encodes the camera images into latent frames, and the transformer splits each latent frame into $M$ patches, one token per patch.
We choose the number of point tokens to equal the number of transformer tokens per frame, and place point token $j$ in transformer token $j$:
\begin{equation}
  h_{j,f} = E_{\text{v}}\big(v_{j,f}\big) + W_{\text{in}}\, z_{j,f},
  \label{eq:stack}
\end{equation}
where $v_{j,f}$ is the video patch, $E_{\text{v}}$ the pretrained patch embedding, and $W_{\text{in}}$ a new linear layer.
A second new layer $W_{\text{out}}$ reads the point latent back out of the final features, next to the pretrained video output head.
Video and points are aligned in time, since latent frame $f$ of both covers the same control steps.
Both new layers are initialized to zero, so at the start of training the model's video prediction is exactly that of the pretrained model,
and the sequence length is unchanged.

\paragraph{Flow matching with separate noise levels.}
We train with flow matching~\cite{lipman2023flowmatching,liu2023rectifiedflow}.
For clean latents $x$ and noise $\epsilon$, a noisy latent at level $\tau \in [0,1]$ is $x_\tau = (1-\tau)\,x + \tau\,\epsilon$, and the model predicts the velocity $u = \epsilon - x$.
Video and points receive their own noise level in every latent frame:
the video level enters through the pretrained time embedding, and the point level through an additional zero-initialized embedding.
A frame can thus be given clean (as context), be generated (noisy), or be absent, separately for video and for points.
The loss is
\begin{equation}
  \mathcal{L}_{\text{wm}} = \sum_{(j,f)\,\in\,\text{noisy}} w_{j,f}\, \big\| \hat{u}_{j,f} - (\epsilon_{j,f} - x_{j,f}) \big\|^2,
  \label{eq:loss}
\end{equation}
summed over the noisy video and point elements.
For points, the weights $w_{j,f}$ balance the gripper, the rest of the robot, static scene, and moving scene,
so that the many static scene tokens do not dominate the few tokens that carry the task-relevant motion.

\paragraph{Point-only action decoder.}
Actions are decoded from the point latent alone.
A small transformer $g_\psi$ reads the point latents of the most recent history frame, of $t_0$, and of the future frames, and outputs the actions for the $K$ future steps.
It is trained in the same run, but its inputs are detached, so the action loss updates only $g_\psi$ and never the world model.
During training it reads either the ground-truth future point latent or the world model's own denoised estimate of it,
so that at inference it works on predicted futures.
Because actions are a function of the predicted point future, any change to the point plan, by the model or by an agent, changes the actions accordingly.

\setcounter{table}{1}\begin{table*}[!th]
  \centering
  \footnotesize
  \setlength{\tabcolsep}{3pt}
  \renewcommand{\arraystretch}{1.05}
  \setlength{\aboverulesep}{1.5pt}
  \setlength{\belowrulesep}{1.5pt}
  \captionsetup{skip=4pt}

  \begin{tabular}{@{}ll*{6}{c}@{}}
    \toprule
    Task & Method
      & \multicolumn{6}{c}{Sequential milestone completion (\%)} \\
    \midrule

    & & \textit{Leg grasped}
      & \textit{Leg in hole}
      & \textit{Leg screwed}
      & & & \\
    \multirow{2}{*}{One leg}
      & Ours
      & \textbf{100.0} & 90.0 & 63.3 & & & \\
      & Ours + agent
      & \textbf{100.0} & \textbf{93.3} & \textbf{70.0}
      & & & \\
    \midrule

    & & \textit{Bulb grasped}
      & \textit{Bulb in socket}
      & \textit{Bulb screwed}
      & \textit{Hood grasped}
      & \textit{Hood placed} & \\
    \multirow{2}{*}{Lamp}
      & Ours
      & 76.7 & 30.0 & 3.3 & 3.3 & 3.3 & \\
      & Ours + agent
      & \textbf{86.7} & \textbf{66.7} & \textbf{53.3}
      & \textbf{53.3} & \textbf{40.0} & \\
    \midrule

    & & \textit{Leg 1 in hole}
      & \textit{Leg 1 screwed}
      & \textit{Leg 2 screwed}
      & \textit{Leg 3 screwed}
      & \textit{Leg 4 screwed} & \\
    \multirow{2}{*}{Square table}
      & Ours
      & \textbf{96.7} & \textbf{86.7}
      & 66.7 & 50.0 & 6.7 & \\
      & Ours + agent
      & 93.3 & \textbf{86.7} & \textbf{70.0}
      & \textbf{56.7} & \textbf{36.7} & \\
    \midrule

    & & \textit{Leg grasped}
      & \textit{Leg in hole}
      & \textit{Leg screwed}
      & \textit{Base grasped}
      & \textit{Base on leg}
      & \textit{Base screwed} \\
    \multirow{2}{*}{Round table}
      & Ours
      & \textbf{100.0} & \textbf{86.7} & \textbf{83.3}
      & \textbf{73.3} & 26.7 & 10.0 \\
      & Ours + agent
      & \textbf{100.0} & 83.3 & 70.0
      & 63.3 & \textbf{53.3} & \textbf{43.3} \\
    \bottomrule
  \end{tabular}

  \caption{
    \textbf{Stage-wise completion on FurnitureBench.}
    Cumulative milestone completion rates (\%)
    over 30 trials per task.
    Milestones are listed in execution order and counted only
    when all preceding milestones have been completed.
    The final milestone in each task corresponds to the
    simulator's task-success criterion.
  }
  \label{tab:steps}
\end{table*}\setcounter{table}{0}
\subsection{Training for prediction and plan completion}
\label{sec:method:training}

We first train the point autoencoder, and then train the world model and action decoder using the resulting point latents.
The world model must support both future prediction from observation history and future completion conditioned on a geometric plan.
To this end, we train these capabilities by varying the availability of future point frames within each training window. 
In most windows, all future point frames are prediction targets.
In the remaining cases, we provide either a clean prefix of randomly sampled length (a partial plan as input) or the complete future point sequence (a full plan conditioned generation).
History frames are always provided as clean context, and future video is always generated.
These regimes respectively train the model to predict scene dynamics from history, continue a partial geometric plan, and generate video conditioned on a complete point plan.

At inference, the model jointly samples future video and point latents from noise, conditioned on the clean observation history.
The point decoder reconstructs metric trajectories using \cref{eq:decode}, and the action decoder maps the point latents to the corresponding robot actions.

\begin{table}[t]
  \centering
  \footnotesize
  \setlength{\tabcolsep}{3pt}
  \begin{tabular}{@{}lccccc@{}}
    \toprule
    Method & one\_leg & lamp & round\_table & square\_table & Avg. \\
    \midrule
    LingBot-VA~\cite{li2026lingbotva} & 20.0 & 0.0 & 0.0 & 0.0 & 5.0 \\
    $\pi_{0.5}$~\cite{black2025pi05}  & 60.0 & 16.7 & 10.0 & 10.0 & 24.2 \\
    \midrule
    Ours                              & 63.3 & 3.3 & 10.0 & 6.7 & 20.8 \\
    Ours + agent                      & 70.0 & 40.0 & 43.3 & 36.7 & 47.5 \\
    \bottomrule
  \end{tabular}
  \caption{
  \textbf{FurnitureBench.} We show the simulation success rate (\%) on four assembly tasks.}
  \label{tab:main}
\end{table}\setcounter{table}{2}
\subsection{Agent steering}
\label{sec:method:steering}

During execution, a vision-language agent receives the current camera images and the model's predicted point trajectories in metric world coordinates.
The agent has no access to simulator state, object identities, or ground-truth future information.
Using the images and predicted geometry, it assesses whether the plan is likely to satisfy the task and edits selected point trajectories to correct anticipated failures.
We encode the edited trajectories into the point latent, partially re-noise them, and apply the world model's denoising process~\cite{meng2022sdedit}.
The model jointly regenerates the future video and point plan, after which the action decoder predicts actions from the regenerated point latent.
Training on partial and complete point plans encourages the regenerated future to remain consistent with the observed scene and the supplied geometric plan.
The point latent therefore provides a shared interface through which agent reasoning influences future prediction and robot control.
We use Claude Opus 5.5 as the agent. 
Agent calls are triggered by stalled progress or predicted task-level inconsistencies, including premature release, revisiting a completed part, or leaving an operation unfinished.
\section{Experiments}
\label{sec:exp}

We evaluate whether the model is an effective policy (\cref{tab:main,tab:robocasa}), how precise its point latent is (\cref{tab:ae}),
whether steering through the point latent improves task success (\cref{fig:agent}), and whether the representation carries over to real data (\cref{tab:real,fig:qual}).

\subsection{Setup}
\begin{table*}[t]
  \centering
  \footnotesize
  \setlength{\tabcolsep}{4pt}
  \begin{tabular}{@{}l ccccc cc@{}}
    \toprule
    Task split & Diffusion Policy~\cite{chi2023diffusionpolicy}$^\dagger$ & $\pi_{0}$~\cite{black2025pi0}$^\dagger$ & $\pi_{0.5}$~\cite{black2025pi05}$^\dagger$
      & GigaWorld-Policy~\cite{ye2026gigaworldpolicy}$^\dagger$ & GR00T N1.5~\cite{nvidia2025gr00tn1}$^\dagger$ & Ours & Ours + agent \\
    \midrule
    Atomic (18 tasks)    & 15.7 & 34.6 & 39.6 & 44.4 & \textbf{50.7} & 38.7 & \underline{46.5} \\
    Composite (16 tasks) & 0.2  & 6.1  & 7.1  & 11.8 & \underline{14.8} & 7.7  & \textbf{27.4} \\
    \bottomrule
  \end{tabular}
  \caption{
  \textbf{RoboCasa365.} Closed-loop success rate (\%) on the 18 seen atomic tasks (short, single-skill tasks)
  and the 16 seen composite tasks (long-horizon tasks that chain several skills), over 30 trials per task.
  $^\dagger$From the official leaderboard~\cite{robocasa2026leaderboard}.}
  \label{tab:robocasa}
\end{table*}
\label{sec:exp:setup}

\paragraph{Benchmarks and data.}
On FurnitureBench~\cite{heo2023furniturebench}, we evaluate four simulated assembly tasks, inserting one leg (\textit{one\_leg}), picking up a lamp (\textit{lamp}), setting up a round table (\textit{round\_table}), and setting up a square table (\textit{square\_table}), which all require a composition of actions.
We train on the simulation demonstrations of the four tasks released with JUICER~\cite{ankile2024juicer}.
On RoboCasa365~\cite{nasiriany2026robocasa365,nasiriany2024robocasa}, we train on the human pretraining demonstrations (300 tasks)
together with the human demonstrations of the seen atomic and seen composite target tasks,
and evaluate on the official target split (18 seen atomic and 16 seen composite tasks).
In both benchmarks, the point clouds carry no labels.

\paragraph{Implementation details.}
We train one model per benchmark, initialized from Wan2.2-TI2V-5B~\cite{wan2025wan}.
The point autoencoder is trained first on the same data, and the world model and action decoder are then trained on its latents (\cref{sec:method:training}).
We train with a batch size of 64 for 100K steps on FurnitureBench and 300K steps on RoboCasa365.

\paragraph{Baselines.}
On FurnitureBench, we fully fine-tune $\pi_{0.5}$~\cite{black2025pi05} and LingBot-VA~\cite{li2026lingbotva} on the same demonstrations following each method's official recipe (details in the supplementary material).
We also compare the model with and without the agent (\cref{sec:method:steering}). On RoboCasa365~\cite{nasiriany2026robocasa365,nasiriany2024robocasa}, we report the official evaluation results of baselines from the leaderboard~\cite{robocasa2026leaderboard}.

\paragraph{Metrics.}
We report the closed-loop success rate over 30 trials per task.
On FurnitureBench, we additionally report the fraction of runs that reach each step of the task in order (\cref{tab:steps});
each step is detected from the simulated part poses, as defined in the supplementary material.

\subsection{Quantitative Results}
\label{sec:exp:main}

\paragraph{FurnitureBench.}
As shown in \cref{tab:main}, agent steering significantly increases average success from 20.8\% to 47.5\%.
The steered model achieves a higher average success than both baselines, $\pi_{0.5}$ at 24.2\% and LingBot-VA at 5.0\%.
Improvements are consistent across all four evaluated tasks, with the largest gains on tasks involving longer assembly sequences.
These results suggest that inspecting and revising predicted plans is particularly valuable when errors in an early interaction can compromise subsequent operations.
The milestone analysis in \cref{tab:steps} further shows that the benefits extend beyond initial grasp acquisition to insertion, fastening, and completion of later assembly stages. This pattern is consistent with steering helping mitigate error accumulation by identifying and correcting anticipated failures before execution.
By evaluating predicted interactions against the overall assembly objective, the agent can revise plans with consideration for subsequent task stages, supporting reasoning and planning across multiple dependent operations.

\begin{figure*}[t]
  \centering
  \includegraphics[width=\linewidth]{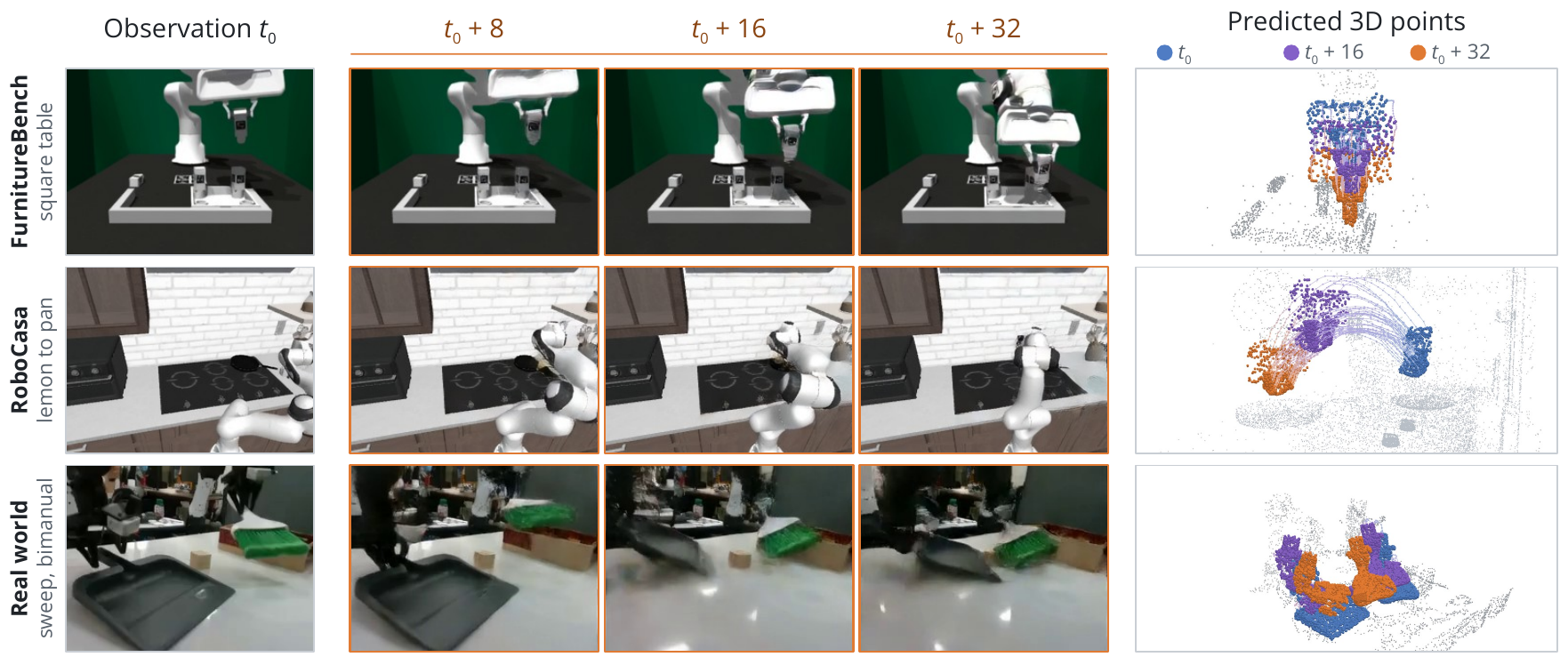}
  \caption{\textbf{Predictions on held-out FurnitureBench, RoboCasa, and real-world windows.}
  From one observation, the model generates the future video and the metric 3D motion of every point;
  the gripper and moving parts are shown at $t_0$, $t_0{+}16$ and $t_0{+}32$.
  Real world: a held-out sweeping episode on a bimanual robot; the 3D points are seen from the side camera's viewpoint.}
  \label{fig:qual}
\end{figure*}
\paragraph{RoboCasa365.}
We further evaluate our method on RoboCasa365~\cite{nasiriany2024robocasa} to verify whether the benefits of steering extend to household activities that compose multiple skills over long horizons.
As shown in \cref{tab:robocasa}, steering increases success on composite tasks from 7.7\% to 27.4\%, the highest among all methods, while comparable on atomic tasks.
Steering also improves performance on atomic tasks, with a substantially larger gain on composite tasks.
This distinction is informative since composite tasks require successful intermediate interactions to establish the conditions for subsequent operations.
The larger improvement on these tasks suggests that geometric plan revision is particularly useful for identifying failures with downstream consequences and maintaining progress across dependent stages.

Together with the FurnitureBench results, the evaluation supports our central idea of augmenting world models with agentic reasoning through an editable geometric interface, enabling agents to assess predicted futures and revise plans toward the overall task objective.

\begin{figure*}[t]
  \centering
  \includegraphics[width=\linewidth]{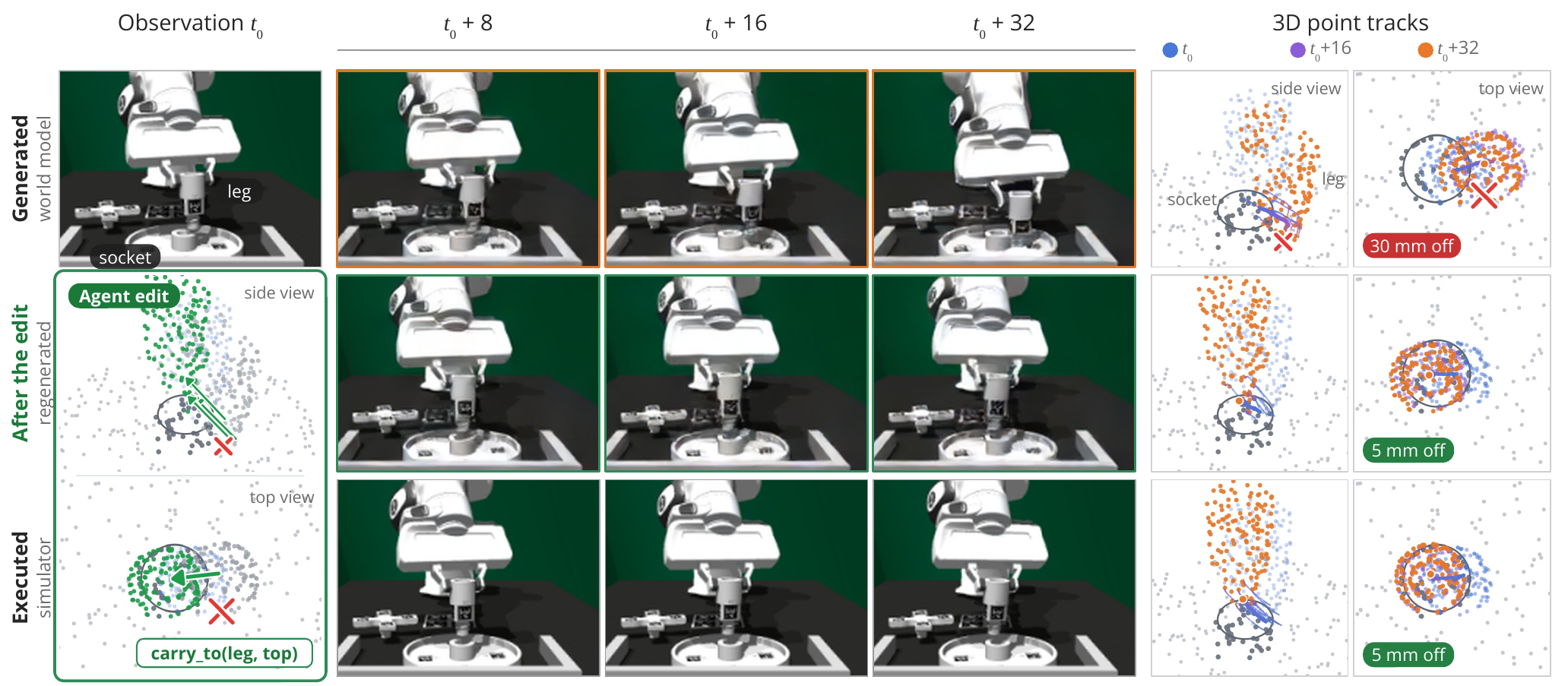}
  \caption{\textbf{Editing a predicted plan on the \textit{round\_table} task.} Top: the initial video and point predictions misalign the leg with the socket.
  Middle: the world model regenerates the future conditioned on the agent's point-plan edit, shown on the left.
  Bottom: the regenerated plan is physically accurate and can be executed through simulation.
  }
  \label{fig:agent_steps}
\end{figure*}
\subsection{Qualitative Results}
\Cref{fig:qual} presents jointly generated videos and metric point trajectories on held-out FurnitureBench, RoboCasa365, and real-world sequences.
The videos provide visual context for the predicted interactions, while the point trajectories expose the direction, extent, and timing of the gripper and manipulated-object motions.
Together, these representations make the predicted behavior interpretable in both visual and geometric terms, allowing planned interactions to be assessed against spatial task requirements before execution.
\Cref{fig:teaser} and \cref{fig:agent_steps} illustrate how this representation supports agentic intervention.
The initial prediction directs the gripper away from the bulb required for the assembly.
The agent identifies this mismatch and edits the point trajectories to redirect the grasp toward the bulb.
Conditioned on the revised plan, the world model regenerates the future video and point trajectories, and the robot executes the corresponding corrected motion.
This example illustrates our central idea: an editable geometric interface allows agent reasoning to produce concrete revisions to world-model predictions and subsequent robot behavior.

\subsection{Point latent accuracy}
\label{sec:exp:latent}
\begin{table}[b]
  \centering
  \footnotesize
  \setlength{\tabcolsep}{2.5pt}
  \begin{tabular}{@{}l cccc cccc@{}}
    \toprule
    & \multicolumn{4}{c}{Round-trip error (mm)} & \multicolumn{4}{c}{Under latent noise (mm)} \\
    \cmidrule(lr){2-5} \cmidrule(l){6-9}
    & Grip. & Robot & Moving & Static & Grip. & Robot & Moving & Static \\
    \midrule
    FB & 0.41 & 0.27 & 1.03 & 0.32 & 0.40 & 0.35 & 0.32 & 0.24 \\
    RC & 1.86 & 1.49 & 3.93 & 0.40 & 2.50 & 1.84 & 1.70 & 0.12 \\
    \bottomrule
  \end{tabular}
  \caption{
  \textbf{Point latent accuracy.} Mean per-point error after encoding and decoding, by point group, over the 32 future steps,
  and the mean displacement of the decoded points when Gaussian noise ($\sigma = 0.1$) is added to the normalized future latent. FB: FurnitureBench; RC: RoboCasa.}
  \label{tab:ae}
\end{table}

We evaluate whether the point latent preserves metric geometry and remains stable under perturbations (\cref{tab:ae}).
Reconstruction accuracy is measured by the mean per-point error after encoding and decoding over 32 future control steps, with separate results for the gripper, the remaining robot, moving scene points, and static scene points.
The representation achieves approximately millimeter-level reconstruction on FurnitureBench, while all reported group-mean errors remain below 4\,mm on RoboCasa365.
We additionally assess sensitivity to latent errors by adding Gaussian noise with $\sigma=0.1$ to the normalized future latent.
Here, the metric measures displacement between the clean and perturbed decoded trajectories, rather than reconstruction error against the reference.
The resulting displacements remain small across the evaluated point groups, supporting stable geometric decoding under the tested perturbation level.
This property is useful when decoding generated latents, whose deviations from the encoded training trajectories should produce limited changes in the reconstructed plan.

\subsection{Ablation Study}
\label{sec:exp:agent}

\begin{figure}[t]
  \centering
  \includegraphics[width=\linewidth]{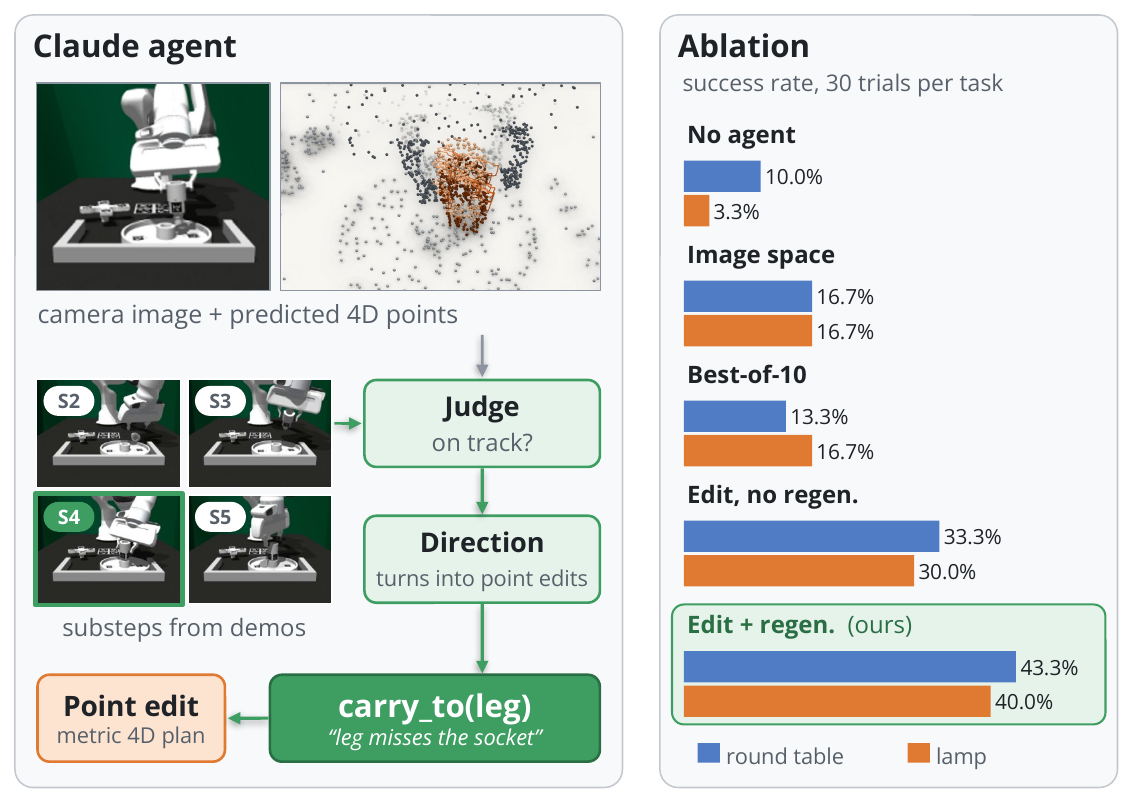}
  \caption{\textbf{Agent steering and ablation.}
  Left: the agent reads the camera image and predicted 4D points, checks progress against substeps (S2 to S5) from demonstrations, and gives a high-level direction, which it turns into a metric point edit.
  Right: success rate over 30 trials per task. Image space: the agent sees only the predicted video and corrects the actions; Best-of-10: the agent selects among 10 generations; Edit, no regen.: the edited plan is decoded to actions without regeneration.}
  \label{fig:agent}
\end{figure}

We ablate two design choices: the interface through which the agent intervenes and the regeneration of the future after an edit.
Experiments are conducted on round\_table and lamp, with the unsteered model as the reference (\cref{fig:agent}).
All variants are evaluated over 30 trials per task.

\paragraph{Intervention interface.}
As shown in \cref{fig:agent}, geometric plan editing outperforms both video-based action correction (the agent corrects actions directly from the generated video) and candidate selection (agent choosing the best action from a set of generated candidates), even when the edited points are decoded directly without regeneration.
This suggests that an explicit geometric representation provides a useful interface for expressing corrections to anticipated interactions.
The comparison with candidate selection further supports the value of allowing the agent to revise a predicted future, expanding its interventions beyond the available samples.

\paragraph{World-model regeneration.}
To isolate the contribution of regeneration, we decode the edited point latent directly into actions without further world-model refinement.
Regenerating the future improves success by an additional 10 percentage points on each task.
These gains suggest that an agent's local correction benefits from being integrated with the remainder of the predicted scene evolution.
Together, the ablations support the complementary roles of geometric intervention and generative refinement: the agent specifies a correction, and the world model revises the broader future from which actions are decoded.
\paragraph{Real-world data.}
\label{sec:exp:real}
On real bimanual data (52 episodes of three tasks, under 20 minutes), with point clouds built from SAM~2~\cite{ravi2024sam2} masks and camera depth, a short training run (10K steps at batch size 16) shows that the world model generalizes fairly well, with fair accuracy on held-out episodes (\cref{tab:real}, last row of \cref{fig:qual}).
In closed-loop evaluation on the robot, a separate model reaches 45\%, 60\% and 90\% success on three tasks (\cref{sec:suppl:real_cl}).

\begin{table}[t]
  \centering
  \footnotesize
  \setlength{\tabcolsep}{4pt}
  \begin{tabular}{@{}lcc@{}}
    \toprule
    & Point error (mm) & Action error (mm) \\
    \midrule
    Encoder--decoder & 5.8  & 3.4 \\
    Rollout          & 18.6 & 7.5 \\
    \bottomrule
  \end{tabular}
  \caption{\textbf{Real-world accuracy.} Mean error over 32 future steps on held-out real bimanual windows,
  when the true future is encoded and decoded and when the future is generated by the world model.}
  \label{tab:real}
\end{table}

\paragraph{Limitations.}
Our approach relies on metric point clouds and temporally consistent point trajectories for training.
Errors in geometric reconstruction, calibration, or tracking can propagate into both future prediction and action generation.
The representation also tracks points observed at the current step, which limits its ability to explicitly represent newly visible surfaces or previously unobserved objects.
Steering also introduces additional agent inference and world-model sampling, creating a tradeoff between deliberation and control responsiveness.
Adaptive intervention and more efficient regeneration could reduce this overhead.
Finally, our quantitative evaluation focuses on simulation; robustness to real sensing noise, uncertain contact dynamics, and physical execution errors requires further validation.
\section{Conclusion}
\label{sec:conclusion}

We presented a framework for augmenting video world models with agentic reasoning through metric 4D point trajectories.
The model jointly generates future video and scene geometry, with robot actions decoded exclusively from the point latent.
This shared geometric representation enables a reasoning agent to inspect predicted interactions, identify anticipated failures, and revise the plan before execution.
Training for both future prediction and plan completion allows the world model to regenerate the future from these edits and produce corresponding robot actions.

Evaluations on FurnitureBench and RoboCasa365 show that geometric steering improves task completion, with particularly strong gains on tasks requiring multiple dependent operations.
Ablations further support the complementary contributions of explicit geometric intervention and world-model regeneration.
Together, these results highlight the value of exposing predicted futures as editable geometric plans, connecting agent reasoning with world-model prediction and robot execution.
\section*{LLM Usage Statement}
AI tools were used to help draft and edit the manuscript, and AI coding assistants were used to help write the research code.
In addition, an agentic vision-language model is part of the proposed method (\cref{sec:method:steering}).
The authors reviewed all text, code, claims, and citations and take full responsibility for them.
{
    \small
    \bibliographystyle{ieeenat_fullname}
    \bibliography{main}

\begin{thebibliography}{82}
\providecommand{\natexlab}[1]{#1}
\providecommand{\url}[1]{\texttt{#1}}
\expandafter\ifx\csname urlstyle\endcsname\relax
  \providecommand{\doi}[1]{doi: #1}\else
  \providecommand{\doi}{doi: \begingroup \urlstyle{rm}\Url}\fi

\bibitem[{Aether Team} et~al.(2025){Aether Team}, Zhu, Wang, Zhou, Chang, Zhou, Li, Chen, Shen, Pang, and He]{zhu2025aether}
{Aether Team}, Haoyi Zhu, Yifan Wang, Jianjun Zhou, Wenzheng Chang, Yang Zhou, Zizun Li, Junyi Chen, Chunhua Shen, Jiangmiao Pang, and Tong He.
\newblock Aether: Geometric-aware unified world modeling.
\newblock \emph{arXiv preprint arXiv:2503.18945}, 2025.

\bibitem[Ankile et~al.(2024)Ankile, Simeonov, Shenfeld, and Agrawal]{ankile2024juicer}
Lars Ankile, Anthony Simeonov, Idan Shenfeld, and Pulkit Agrawal.
\newblock {JUICER}: Data-efficient imitation learning for robotic assembly.
\newblock In \emph{IEEE/RSJ International Conference on Intelligent Robots and Systems}, 2024.

\bibitem[Assran et~al.(2025)Assran, Bardes, Fan, Garrido, Howes, Komeili, Muckley, Rizvi, Roberts, Sinha, Zholus, Arnaud, Gejji, Martin, Hogan, Dugas, Bojanowski, Khalidov, Labatut, Massa, Szafraniec, Krishnakumar, Li, Ma, Chandar, Meier, LeCun, Rabbat, and Ballas]{assran2025vjepa2}
Mido Assran, Adrien Bardes, David Fan, Quentin Garrido, Russell Howes, Mojtaba Komeili, Matthew Muckley, Ammar Rizvi, Claire Roberts, Koustuv Sinha, Artem Zholus, Sergio Arnaud, Abha Gejji, Ada Martin, Francois~Robert Hogan, Daniel Dugas, Piotr Bojanowski, Vasil Khalidov, Patrick Labatut, Francisco Massa, Marc Szafraniec, Kapil Krishnakumar, Yong Li, Xiaodong Ma, Sarath Chandar, Franziska Meier, Yann LeCun, Michael Rabbat, and Nicolas Ballas.
\newblock {V-JEPA 2}: Self-supervised video models enable understanding, prediction and planning.
\newblock \emph{arXiv preprint arXiv:2506.09985}, 2025.

\bibitem[Bharadhwaj et~al.(2024)Bharadhwaj, Mottaghi, Gupta, and Tulsiani]{bharadhwaj2024track2act}
Homanga Bharadhwaj, Roozbeh Mottaghi, Abhinav Gupta, and Shubham Tulsiani.
\newblock {Track2Act}: Predicting point tracks from internet videos enables generalizable robot manipulation.
\newblock In \emph{European Conference on Computer Vision}, 2024.

\bibitem[Bi et~al.(2025)Bi, Tan, Xie, Wang, Huang, Liu, Zhao, Feng, Xiang, Rong, Zhao, Liu, Su, Ma, Su, and Zhu]{bi2025motus}
Hongzhe Bi, Hengkai Tan, Shenghao Xie, Zeyuan Wang, Shuhe Huang, Haitian Liu, Ruowen Zhao, Yao Feng, Chendong Xiang, Yinze Rong, Hongyan Zhao, Hanyu Liu, Zhizhong Su, Lei Ma, Hang Su, and Jun Zhu.
\newblock Motus: A unified latent action world model.
\newblock \emph{arXiv preprint arXiv:2512.13030}, 2025.

\bibitem[Black et~al.(2025)Black, Brown, Driess, Esmail, Equi, Finn, Fusai, Groom, Hausman, Ichter, Jakubczak, Jones, Ke, Levine, Li-Bell, Mothukuri, Nair, Pertsch, Shi, Tanner, Vuong, Walling, Wang, and Zhilinsky]{black2025pi0}
Kevin Black, Noah Brown, Danny Driess, Adnan Esmail, Michael Equi, Chelsea Finn, Niccolo Fusai, Lachy Groom, Karol Hausman, Brian Ichter, Szymon Jakubczak, Tim Jones, Liyiming Ke, Sergey Levine, Adrian Li-Bell, Mohith Mothukuri, Suraj Nair, Karl Pertsch, Lucy~Xiaoyang Shi, James Tanner, Quan Vuong, Anna Walling, Haohuan Wang, and Ury Zhilinsky.
\newblock $\pi_0$: A vision-language-action flow model for general robot control.
\newblock In \emph{Robotics: Science and Systems}, 2025.

\bibitem[Byravan and Fox(2017)]{byravan2017se3nets}
Arunkumar Byravan and Dieter Fox.
\newblock {SE3-Nets}: Learning rigid body motion using deep neural networks.
\newblock In \emph{IEEE International Conference on Robotics and Automation}, 2017.

\bibitem[Cheang et~al.(2024)Cheang, Chen, Jing, Kong, Li, Li, Liu, Wu, Xu, Yang, Zhang, and Zhu]{cheang2024gr2}
Chi-Lam Cheang, Guangzeng Chen, Ya Jing, Tao Kong, Hang Li, Yifeng Li, Yuxiao Liu, Hongtao Wu, Jiafeng Xu, Yichu Yang, Hanbo Zhang, and Minzhao Zhu.
\newblock {GR-2}: A generative video-language-action model with web-scale knowledge for robot manipulation.
\newblock \emph{arXiv preprint arXiv:2410.06158}, 2024.

\bibitem[Chen et~al.(2026)Chen, Li, Xu, Ma, Yang, Wang, Yang, An, Guan, Liu, Si, Huang, Liu, Liu, Huang, and Wang]{chen2026flowwam}
Yixiang Chen, Peiyan Li, Yuan Xu, Qisen Ma, Jiabing Yang, Kai Wang, Jianhua Yang, Dong An, He Guan, Gaoteng Liu, Jianlou Si, Jun Huang, Jing Liu, Nianfeng Liu, Yan Huang, and Liang Wang.
\newblock {FlowWAM}: Optical flow as a unified action representation for world action models.
\newblock \emph{arXiv preprint arXiv:2607.13017}, 2026.

\bibitem[Chen et~al.(2025)Chen, Liu, Zhuo, Ren, Tao, Zhu, Hong, Pan, and Liu]{chen20254dnex}
Zhaoxi Chen, Tianqi Liu, Long Zhuo, Jiawei Ren, Zeng Tao, He Zhu, Fangzhou Hong, Liang Pan, and Ziwei Liu.
\newblock {4DNeX}: Feed-forward {4D} generative modeling made easy.
\newblock \emph{arXiv preprint arXiv:2508.13154}, 2025.

\bibitem[Chi et~al.(2023)Chi, Feng, Du, Xu, Cousineau, Burchfiel, and Song]{chi2023diffusionpolicy}
Cheng Chi, Siyuan Feng, Yilun Du, Zhenjia Xu, Eric Cousineau, Benjamin Burchfiel, and Shuran Song.
\newblock Diffusion policy: Visuomotor policy learning via action diffusion.
\newblock In \emph{Robotics: Science and Systems}, 2023.

\bibitem[Chu et~al.(2025)Chu, He, Chen, Zhang, Xu, Xia, Wang, Yi, Liu, Zhao, Liu, Zhang, and Yang]{chu2025wanmove}
Ruihang Chu, Yefei He, Zhekai Chen, Shiwei Zhang, Xiaogang Xu, Bin Xia, Dingdong Wang, Hongwei Yi, Xihui Liu, Hengshuang Zhao, Yu Liu, Yingya Zhang, and Yujiu Yang.
\newblock {Wan-Move}: Motion-controllable video generation via latent trajectory guidance.
\newblock In \emph{Advances in Neural Information Processing Systems}, 2025.

\bibitem[Dai et~al.(2024)Dai, Lee, Fazeli, and Chai]{dai2024racer}
Yinpei Dai, Jayjun Lee, Nima Fazeli, and Joyce Chai.
\newblock {RACER}: Rich {Language-Guided} failure recovery policies for imitation learning.
\newblock \emph{arXiv preprint arXiv:2409.14674}, 2024.

\bibitem[Dharmarajan et~al.(2025)Dharmarajan, Huang, Wu, Fei-Fei, and Zhang]{dharmarajan2025dream2flow}
Karthik Dharmarajan, Wenlong Huang, Jiajun Wu, Li Fei-Fei, and Ruohan Zhang.
\newblock {Dream2Flow}: Bridging video generation and {Open-World} manipulation with {3D} object flow.
\newblock \emph{arXiv preprint arXiv:2512.24766}, 2025.

\bibitem[Du et~al.(2023{\natexlab{a}})Du, Yang, Dai, Dai, Nachum, Tenenbaum, Schuurmans, and Abbeel]{du2023unipi}
Yilun Du, Mengjiao Yang, Bo Dai, Hanjun Dai, Ofir Nachum, Joshua~B. Tenenbaum, Dale Schuurmans, and Pieter Abbeel.
\newblock Learning universal policies via text-guided video generation.
\newblock In \emph{Advances in Neural Information Processing Systems}, 2023{\natexlab{a}}.

\bibitem[Du et~al.(2023{\natexlab{b}})Du, Yang, Florence, Xia, Wahid, Ichter, Sermanet, Yu, Abbeel, Tenenbaum, Kaelbling, Zeng, and Tompson]{du2023vlp}
Yilun Du, Mengjiao Yang, Pete Florence, Fei Xia, Ayzaan Wahid, Brian Ichter, Pierre Sermanet, Tianhe Yu, Pieter Abbeel, Joshua~B. Tenenbaum, Leslie Kaelbling, Andy Zeng, and Jonathan Tompson.
\newblock Video language planning.
\newblock \emph{arXiv preprint arXiv:2310.10625}, 2023{\natexlab{b}}.

\bibitem[Ebert et~al.(2018)Ebert, Finn, Dasari, Xie, Lee, and Levine]{ebert2018visualforesight}
Frederik Ebert, Chelsea Finn, Sudeep Dasari, Annie Xie, Alex Lee, and Sergey Levine.
\newblock Visual foresight: Model-based deep reinforcement learning for vision-based robotic control.
\newblock \emph{arXiv preprint arXiv:1812.00568}, 2018.

\bibitem[Eisner et~al.(2022)Eisner, Zhang, and Held]{eisner2022flowbot3d}
Ben Eisner, Harry Zhang, and David Held.
\newblock {FlowBot3D}: Learning {3D} articulation flow to manipulate articulated objects.
\newblock In \emph{Robotics: Science and Systems}, 2022.

\bibitem[Finn and Levine(2017)]{finn2017visualforesight}
Chelsea Finn and Sergey Levine.
\newblock Deep visual foresight for planning robot motion.
\newblock In \emph{IEEE International Conference on Robotics and Automation}, 2017.

\bibitem[Gao et~al.(2025)Gao, Zhang, Xu, Zhehao, and Shao]{gao2025flip}
Chongkai Gao, Haozhuo Zhang, Zhixuan Xu, Cai Zhehao, and Lin Shao.
\newblock Flip: Flow-centric generative planning as general-purpose manipulation world model.
\newblock In \emph{International Conference on Learning Representations}, pages 21927--21948, 2025.

\bibitem[Gao et~al.(2026{\natexlab{a}})Gao, Huang, Chen, Shao, Du, Wu, Zhang, and Fei-Fei]{gao2026dream}
Chongkai Gao, Wenlong Huang, Haonan Chen, Lin Shao, Yilun Du, Jiajun Wu, Ruohan Zhang, and Li Fei-Fei.
\newblock Dream what i can: Sparse visual planning for long-horizon robot manipulation.
\newblock \emph{arXiv preprint arXiv:2610.24981}, 2026{\natexlab{a}}.

\bibitem[Gao et~al.(2026{\natexlab{b}})Gao, Liu, Chi, Huang, Fei, Hou, Zhang, Lin, Fang, and Shao]{gao2026vla}
Chongkai Gao, Zixuan Liu, Zhenghao Chi, Junshan Huang, Xin Fei, Yiwen Hou, Yuxuan Zhang, Yudi Lin, Zhirui Fang, and Lin Shao.
\newblock Vla-os: Structuring and dissecting planning representations and paradigms in vision-language-action models.
\newblock \emph{Advances in Neural Information Processing Systems}, 38:\penalty0 136705--136736, 2026{\natexlab{b}}.

\bibitem[Guan et~al.(2026)Guan, Zhao, Pei, Chen, Solin, and Kannala]{guan2026jopat}
Jiarui Guan, Wenshuai Zhao, Yue Pei, Ziliang Chen, Arno Solin, and Juho Kannala.
\newblock Point tracking improves world action models.
\newblock \emph{arXiv preprint arXiv:2605.23856}, 2026.

\bibitem[Guo et~al.(2026)Guo, Li, Li, Chen, Sun, Su, Wang, Zhang, Li, and Liu]{guo2026xwam}
Jun Guo, Qiwei Li, Peiyan Li, Zilong Chen, Nan Sun, Yifei Su, Heyun Wang, Yuan Zhang, Xinghang Li, and Huaping Liu.
\newblock Unified {4D} world action modeling from video priors with asynchronous denoising.
\newblock \emph{arXiv preprint arXiv:2604.26694}, 2026.

\bibitem[Guo et~al.(2024)Guo, Hu, Zhang, Wang, Chen, Lu, and Chen]{guo2024pad}
Yanjiang Guo, Yucheng Hu, Jianke Zhang, Yen-Jen Wang, Xiaoyu Chen, Chaochao Lu, and Jianyu Chen.
\newblock {Prediction with Action}: Visual policy learning via joint denoising process.
\newblock In \emph{Advances in Neural Information Processing Systems}, 2024.

\bibitem[Heo et~al.(2023)Heo, Lee, Lee, and Lim]{heo2023furniturebench}
Minho Heo, Youngwoon Lee, Doohyun Lee, and Joseph~J. Lim.
\newblock {FurnitureBench}: Reproducible real-world benchmark for long-horizon complex manipulation.
\newblock In \emph{Robotics: Science and Systems}, 2023.

\bibitem[Huang et~al.(2026{\natexlab{a}})Huang, Wu, Xu, Zhang, Wang, You, Xu, and Huang]{huang2026forewam}
Jiakai Huang, Zhongbo Wu, Siyu Xu, Zheng Zhang, Zihan Wang, Shan You, Chang Xu, and Tao Huang.
\newblock Foresight without seeing: Latent futures for world action models.
\newblock \emph{arXiv preprint arXiv:2608.11605}, 2026{\natexlab{a}}.

\bibitem[Huang et~al.(2023)Huang, Wang, Zhang, Li, Wu, and Fei-Fei]{huang2023voxposer}
Wenlong Huang, Chen Wang, Ruohan Zhang, Yunzhu Li, Jiajun Wu, and Li Fei-Fei.
\newblock {VoxPoser}: Composable {3D} value maps for robotic manipulation with language models.
\newblock \emph{arXiv preprint arXiv:2307.05973}, 2023.

\bibitem[Huang et~al.(2024)Huang, Wang, Li, Zhang, and Fei-Fei]{huang2024rekep}
Wenlong Huang, Chen Wang, Yunzhu Li, Ruohan Zhang, and Li Fei-Fei.
\newblock {ReKep}: {Spatio-Temporal} reasoning of relational keypoint constraints for robotic manipulation.
\newblock \emph{arXiv preprint arXiv:2409.01652}, 2024.

\bibitem[Huang et~al.(2026{\natexlab{b}})Huang, Chao, Mousavian, Liu, Fox, Mo, and Fei-Fei]{huang2026pointworld}
Wenlong Huang, Yu-Wei Chao, Arsalan Mousavian, Ming-Yu Liu, Dieter Fox, Kaichun Mo, and Li Fei-Fei.
\newblock {PointWorld}: Scaling {3D} world models for in-the-wild robotic manipulation.
\newblock \emph{arXiv preprint arXiv:2601.03782}, 2026{\natexlab{b}}.

\bibitem[Hung et~al.(2026)Hung, Duisterhof, and Ichnowski]{hung2026pointr}
Adam Hung, Bardienus~Pieter Duisterhof, and Jeffrey Ichnowski.
\newblock {3PoinTr}: From human videos to robot policies with {3D} {Point-Track} plans.
\newblock \emph{arXiv preprint arXiv:2603.08485}, 2026.

\bibitem[Hwang et~al.(2026)Hwang, Lee, Kim, Jang, Jin, Mun, Park, Lee, Kim, and Choo]{hwang2026hamster3d}
Dongyoon Hwang, Byungkun Lee, Dongjin Kim, Hyojin Jang, Hoiyeong Jin, Jueun Mun, Minho Park, Hojoon Lee, Hyunseung Kim, and Jaegul Choo.
\newblock {3D HAMSTER}: Bridging planning and control in hierarchical vision language action models through {3D} trajectory guidance.
\newblock In \emph{IEEE/RSJ International Conference on Intelligent Robots and Systems (IROS)}, 2026.

\bibitem[Janner et~al.(2022)Janner, Du, Tenenbaum, and Levine]{janner2022diffuser}
Michael Janner, Yilun Du, Joshua~B. Tenenbaum, and Sergey Levine.
\newblock Planning with diffusion for flexible behavior synthesis.
\newblock In \emph{International Conference on Machine Learning}, 2022.

\bibitem[Jeon et~al.(2026)Jeon, Hong, Kim, Lee, Park, Lee, Baek, Kim, Lim, Joo, Pollefeys, Xie, and Shin]{jeon2026vpm}
Byungwoo Jeon, Sunghwan Hong, Dohyeon Kim, Jonghoon Lee, Jungwoo Park, Inhee Lee, Doosan Baek, Jinil Kim, Taehyun Lim, Hanbyul Joo, Marc Pollefeys, Saining Xie, and Jinwoo Shin.
\newblock Learning the {4D} world through point trajectory forecasting.
\newblock \emph{arXiv preprint arXiv:2610.28594}, 2026.

\bibitem[Kim et~al.(2026)Kim, Gao, Lin, Lin, Ge, Lam, Liang, Song, Liu, Finn, and Gu]{kim2026cosmospolicy}
Moo~Jin Kim, Yihuai Gao, Tsung-Yi Lin, Yen-Chen Lin, Yunhao Ge, Grace Lam, Percy Liang, Shuran Song, Ming-Yu Liu, Chelsea Finn, and Jinwei Gu.
\newblock Cosmos policy: Fine-tuning video models for visuomotor control and planning.
\newblock \emph{arXiv preprint arXiv:2601.16163}, 2026.

\bibitem[Ko et~al.(2023)Ko, Mao, Du, Sun, and Tenenbaum]{ko2023avdc}
Po-Chen Ko, Jiayuan Mao, Yilun Du, Shao-Hua Sun, and Joshua~B. Tenenbaum.
\newblock Learning to act from actionless videos through dense correspondences.
\newblock \emph{arXiv preprint arXiv:2310.08576}, 2023.

\bibitem[Kwok et~al.(2025)Kwok, Agia, Sinha, Foutter, Li, Stoica, Mirhoseini, and Pavone]{kwok2025robomonkey}
Jacky Kwok, Christopher Agia, Rohan Sinha, Matt Foutter, Shulu Li, Ion Stoica, Azalia Mirhoseini, and Marco Pavone.
\newblock {RoboMonkey}: Scaling {Test-Time} sampling and verification for {Vision-Language-Action} models.
\newblock \emph{arXiv preprint arXiv:2506.17811}, 2025.

\bibitem[Lee et~al.(2025)Lee, Duan, Fang, Deng, Liu, Li, Fang, Zhang, Wang, Lee, Han, Pumacay, Wu, Hendrix, Farley, VanderBilt, Farhadi, Fox, and Krishna]{lee2025molmoact}
Jason Lee, Jiafei Duan, Haoquan Fang, Yuquan Deng, Shuo Liu, Boyang Li, Bohan Fang, Jieyu Zhang, Yi~Ru Wang, Sangho Lee, Winson Han, Wilbert Pumacay, Angelica Wu, Rose Hendrix, Karen Farley, Eli VanderBilt, Ali Farhadi, Dieter Fox, and Ranjay Krishna.
\newblock {MolmoAct}: Action reasoning models that can reason in space.
\newblock \emph{arXiv preprint arXiv:2508.07917}, 2025.

\bibitem[Li et~al.(2026)Li, Zhang, Luo, Yang, Wang, Han, Yu, Gao, Xue, Zhu, Shen, and Xu]{li2026lingbotva}
Lin Li, Qihang Zhang, Yiming Luo, Shuai Yang, Ruilin Wang, Fei Han, Mingrui Yu, Zelin Gao, Nan Xue, Xing Zhu, Yujun Shen, and Yinghao Xu.
\newblock Causal world modeling for robot control.
\newblock \emph{arXiv preprint arXiv:2601.21998}, 2026.

\bibitem[Li et~al.(2025{\natexlab{a}})Li, Gao, Sadigh, and Song]{li2025uva}
Shuang Li, Yihuai Gao, Dorsa Sadigh, and Shuran Song.
\newblock Unified video action model.
\newblock \emph{arXiv preprint arXiv:2503.00200}, 2025{\natexlab{a}}.

\bibitem[Li et~al.(2025{\natexlab{b}})Li, Deng, Zhang, Jang, Memmel, Yu, Garrett, Ramos, Fox, Li, Gupta, and Goyal]{li2025hamster}
Yi Li, Yuquan Deng, Jesse Zhang, Joel Jang, Marius Memmel, Raymond Yu, Caelan~Reed Garrett, Fabio Ramos, Dieter Fox, Anqi Li, Abhishek Gupta, and Ankit Goyal.
\newblock {HAMSTER}: Hierarchical action models for open-world robot manipulation.
\newblock In \emph{International Conference on Learning Representations}, 2025{\natexlab{b}}.

\bibitem[Lipman et~al.(2022)Lipman, Chen, Ben-Hamu, Nickel, and Le]{lipman2023flowmatching}
Yaron Lipman, Ricky T.~Q. Chen, Heli Ben-Hamu, Maximilian Nickel, and Matt Le.
\newblock Flow matching for generative modeling.
\newblock \emph{arXiv preprint arXiv:2210.02747}, 2022.

\bibitem[Liu et~al.(2022)Liu, Gong, and Liu]{liu2023rectifiedflow}
Xingchao Liu, Chengyue Gong, and Qiang Liu.
\newblock Flow straight and fast: Learning to generate and transfer data with rectified flow.
\newblock \emph{arXiv preprint arXiv:2209.03003}, 2022.

\bibitem[Liu et~al.(2023)Liu, Bahety, and Song]{liu2023reflect}
Zeyi Liu, Arpit Bahety, and Shuran Song.
\newblock {REFLECT}: Summarizing robot experiences for failure explanation and correction.
\newblock In \emph{Conference on Robot Learning}, 2023.

\bibitem[Meng et~al.(2021)Meng, He, Song, Song, Wu, Zhu, and Ermon]{meng2022sdedit}
Chenlin Meng, Yutong He, Yang Song, Jiaming Song, Jiajun Wu, Jun-Yan Zhu, and Stefano Ermon.
\newblock {SDEdit}: Guided image synthesis and editing with stochastic differential equations.
\newblock \emph{arXiv preprint arXiv:2108.01073}, 2021.

\bibitem[Motamed et~al.(2025)Motamed, Culp, Swersky, Jaini, and Geirhos]{motamed2025physicsiq}
Saman Motamed, Laura Culp, Kevin Swersky, Priyank Jaini, and Robert Geirhos.
\newblock Do generative video models understand physical principles?
\newblock \emph{arXiv preprint arXiv:2501.09038}, 2025.

\bibitem[Nasiriany et~al.(2024)Nasiriany, Maddukuri, Zhang, Parikh, Lo, Joshi, Mandlekar, and Zhu]{nasiriany2024robocasa}
Soroush Nasiriany, Abhiram Maddukuri, Lance Zhang, Adeet Parikh, Aaron Lo, Abhishek Joshi, Ajay Mandlekar, and Yuke Zhu.
\newblock {RoboCasa}: Large-scale simulation of everyday tasks for generalist robots.
\newblock In \emph{Robotics: Science and Systems}, 2024.

\bibitem[Nasiriany et~al.(2026)Nasiriany, Nasiriany, Maddukuri, and Zhu]{nasiriany2026robocasa365}
Soroush Nasiriany, Sepehr Nasiriany, Abhiram Maddukuri, and Yuke Zhu.
\newblock {RoboCasa365}: A large-scale simulation framework for training and benchmarking generalist robots.
\newblock In \emph{International Conference on Learning Representations}, 2026.

\bibitem[{NVIDIA} et~al.(2025){NVIDIA}, Bjorck, Casta{\~n}eda, Cherniadev, Da, Ding, Fan, Fang, Fox, Hu, Huang, Jang, Jiang, Kautz, Kundalia, Lao, Li, Lin, Lin, Liu, Llontop, Magne, Mandlekar, Narayan, Nasiriany, Reed, Tan, Wang, Wang, Wang, Wang, Xiang, Xie, Xu, Xu, Ye, Yu, Zhang, Zhang, Zhao, Zheng, and Zhu]{nvidia2025gr00tn1}
{NVIDIA}, Johan Bjorck, Fernando Casta{\~n}eda, Nikita Cherniadev, Xingye Da, Runyu Ding, Linxi Fan, Yu Fang, Dieter Fox, Fengyuan Hu, Spencer Huang, Joel Jang, Zhenyu Jiang, Jan Kautz, Kaushil Kundalia, Lawrence Lao, Zhiqi Li, Zongyu Lin, Kevin Lin, Guilin Liu, Edith Llontop, Loic Magne, Ajay Mandlekar, Avnish Narayan, Soroush Nasiriany, Scott Reed, You~Liang Tan, Guanzhi Wang, Zu Wang, Jing Wang, Qi Wang, Jiannan Xiang, Yuqi Xie, Yinzhen Xu, Zhenjia Xu, Seonghyeon Ye, Zhiding Yu, Ao Zhang, Hao Zhang, Yizhou Zhao, Ruijie Zheng, and Yuke Zhu.
\newblock {GR00T N1}: An open foundation model for generalist humanoid robots.
\newblock \emph{arXiv preprint arXiv:2503.14734}, 2025.

\bibitem[Pan et~al.(2025)Pan, Zhang, Wu, Zhao, Gao, and Dong]{pan2025omnimanip}
Mingjie Pan, Jiyao Zhang, Tianshu Wu, Yinghao Zhao, Wenlong Gao, and Hao Dong.
\newblock {OmniManip}: Towards general robotic manipulation via {Object-Centric} interaction primitives as spatial constraints.
\newblock \emph{arXiv preprint arXiv:2501.03841}, 2025.

\bibitem[{Physical Intelligence} et~al.(2025){Physical Intelligence}, Black, Brown, Darpinian, Dhabalia, Driess, Esmail, Equi, Finn, Fusai, Galliker, Ghosh, Groom, Hausman, Ichter, Jakubczak, Jones, Ke, LeBlanc, Levine, Li-Bell, Mothukuri, Nair, Pertsch, Ren, Shi, Smith, Springenberg, Stachowicz, Tanner, Vuong, Walke, Walling, Wang, Yu, and Zhilinsky]{black2025pi05}
{Physical Intelligence}, Kevin Black, Noah Brown, James Darpinian, Karan Dhabalia, Danny Driess, Adnan Esmail, Michael Equi, Chelsea Finn, Niccolo Fusai, Manuel~Y. Galliker, Dibya Ghosh, Lachy Groom, Karol Hausman, Brian Ichter, Szymon Jakubczak, Tim Jones, Liyiming Ke, Devin LeBlanc, Sergey Levine, Adrian Li-Bell, Mohith Mothukuri, Suraj Nair, Karl Pertsch, Allen~Z. Ren, Lucy~Xiaoyang Shi, Laura Smith, Jost~Tobias Springenberg, Kyle Stachowicz, James Tanner, Quan Vuong, Homer Walke, Anna Walling, Haohuan Wang, Lili Yu, and Ury Zhilinsky.
\newblock $\pi_{0.5}$: a vision-language-action model with open-world generalization.
\newblock \emph{arXiv preprint arXiv:2504.16054}, 2025.

\bibitem[Qi et~al.(2017)Qi, Su, Mo, and Guibas]{qi2017pointnet}
Charles~R. Qi, Hao Su, Kaichun Mo, and Leonidas~J. Guibas.
\newblock {PointNet}: Deep learning on point sets for {3D} classification and segmentation.
\newblock In \emph{Proceedings of the IEEE Conference on Computer Vision and Pattern Recognition (CVPR)}, 2017.

\bibitem[Qi et~al.(2025)Qi, Yin, Zhu, Du, and Yang]{qi2025gpc}
Han Qi, Haocheng Yin, Aris Zhu, Yilun Du, and Heng Yang.
\newblock {Inference-Time} enhancement of generative robot policies via predictive world modeling.
\newblock \emph{arXiv preprint arXiv:2502.00622}, 2025.

\bibitem[Ravi et~al.(2024)Ravi, Gabeur, Hu, Hu, Ryali, Ma, Khedr, R{\"a}dle, Rolland, Gustafson, Mintun, Pan, Alwala, Carion, Wu, Girshick, Doll{\'a}r, and Feichtenhofer]{ravi2024sam2}
Nikhila Ravi, Valentin Gabeur, Yuan-Ting Hu, Ronghang Hu, Chaitanya Ryali, Tengyu Ma, Haitham Khedr, Roman R{\"a}dle, Chloe Rolland, Laura Gustafson, Eric Mintun, Junting Pan, Kalyan~Vasudev Alwala, Nicolas Carion, Chao-Yuan Wu, Ross Girshick, Piotr Doll{\'a}r, and Christoph Feichtenhofer.
\newblock {SAM} 2: Segment anything in images and videos.
\newblock \emph{arXiv preprint arXiv:2408.00714}, 2024.

\bibitem[{Rhoda AI Team}(2026{\natexlab{a}})]{rhoda2026dva}
{Rhoda AI Team}.
\newblock Causal video models are data-efficient robot policy learners.
\newblock \emph{Rhoda AI Blog}, 2026{\natexlab{a}}.
\newblock Research blog, March 10, 2026.

\bibitem[{Rhoda AI Team}(2026{\natexlab{b}})]{rhoda2026mobile}
{Rhoda AI Team}.
\newblock {Mobile DVA}: A single video-action policy for manipulation and mobility.
\newblock \emph{Rhoda AI Blog}, 2026{\natexlab{b}}.
\newblock Research blog, November 3, 2026.

\bibitem[{Robbyant Team} et~al.(2026){Robbyant Team}, Gao, Wang, Zeng, Zhu, Cheng, Li, Wang, Xu, Ma, Chen, Liu, Cheng, Yao, Zhu, Meng, Zheng, Bai, Chen, Shen, Yu, Zhu, Shen, and Ouyang]{robbyant2026lingbotworld}
{Robbyant Team}, Zelin Gao, Qiuyu Wang, Yanhong Zeng, Jiapeng Zhu, Ka~Leong Cheng, Yixuan Li, Hanlin Wang, Yinghao Xu, Shuailei Ma, Yihang Chen, Jie Liu, Yansong Cheng, Yao Yao, Jiayi Zhu, Yihao Meng, Kecheng Zheng, Qingyan Bai, Jingye Chen, Zehong Shen, Yue Yu, Xing Zhu, Yujun Shen, and Hao Ouyang.
\newblock Advancing open-source world models.
\newblock \emph{arXiv preprint arXiv:2601.20540}, 2026.

\bibitem[{RoboCasa Team}(2026)]{robocasa2026leaderboard}
{RoboCasa Team}.
\newblock {RoboCasa365} leaderboard.
\newblock \url{https://robocasa.ai/leaderboard.html}, 2026.
\newblock Accessed November 15, 2026.

\bibitem[Shen et~al.(2025)Shen, Wei, Du, Liang, Lu, Yang, Zheng, and Guo]{shen2025videovla}
Yichao Shen, Fangyun Wei, Zhiying Du, Yaobo Liang, Yan Lu, Jiaolong Yang, Nanning Zheng, and Baining Guo.
\newblock {VideoVLA}: Video generators can be generalizable robot manipulators.
\newblock In \emph{Advances in Neural Information Processing Systems}, 2025.

\bibitem[{Team Wan} et~al.(2025){Team Wan}, Wang, Ai, Wen, Mao, Xie, Chen, Yu, Zhao, Yang, Zeng, Wang, et~al.]{wan2025wan}
{Team Wan}, Ang Wang, Baole Ai, Bin Wen, Chaojie Mao, Chen-Wei Xie, Di Chen, Feiwu Yu, Haiming Zhao, Jianxiao Yang, Jianyuan Zeng, Jiayu Wang, et~al.
\newblock Wan: Open and advanced large-scale video generative models.
\newblock \emph{arXiv preprint arXiv:2503.20314}, 2025.

\bibitem[Tian et~al.(2026)Tian, Li, Wang, Lin, Wang, Zhan, Lu, and Yang]{tian2026uniflowwam}
Jialin Tian, Zhuofan Li, Xinkai Wang, Bokai Lin, Chenyi Wang, Xinyu Zhan, Cewu Lu, and Lixin Yang.
\newblock {UniFlowWAM}: A unified {World-Action} model with visual semantics and {4D} geometry.
\newblock \emph{arXiv preprint arXiv:2610.30991}, 2026.

\bibitem[Tian et~al.(2025)Tian, Yang, Zeng, Wang, Lin, Dong, and Pang]{tian2025seer}
Yang Tian, Sizhe Yang, Jia Zeng, Ping Wang, Dahua Lin, Hao Dong, and Jiangmiao Pang.
\newblock Predictive inverse dynamics models are scalable learners for robotic manipulation.
\newblock In \emph{International Conference on Learning Representations}, 2025.

\bibitem[Tong et~al.(2026)Tong, Jiang, Feng, Liu, and Gu]{tong2026pointaction}
Mutian Tong, Han Jiang, Qiao Feng, Lingjie Liu, and Jiatao Gu.
\newblock {PointAction}: {3D} points as universal action representations for robot control.
\newblock \emph{arXiv preprint arXiv:2606.03943}, 2026.

\bibitem[Wang et~al.(2025)Wang, Huang, Fang, Yang, and Ma]{wang2025ati}
Angtian Wang, Haibin Huang, Jacob~Zhiyuan Fang, Yiding Yang, and Chongyang Ma.
\newblock {ATI}: Any trajectory instruction for controllable video generation.
\newblock \emph{arXiv preprint arXiv:2505.22944}, 2025.

\bibitem[Wei et~al.(2026)Wei, Bai, Yue, Wang, Guo, Chen, Pu, Wu, Yue, Li, Qiu, Liu, Ge, Zhou, Chen, and Ge]{wei2026xpace}
Jiacheng Wei, Jerry Bai, Xiaoyu Yue, Zidong Wang, Xiaoyang Guo, Cheng Chen, Fanqi Pu, Fan Wu, Zhixu Yue, Yizhuo Li, Feng Qiu, Bo Liu, Yuying Ge, Hui Zhou, Chenyi Chen, and Yixiao Ge.
\newblock {XPACE}: Joint world and action modeling from heterogeneous experience.
\newblock \emph{arXiv preprint arXiv:2609.17372}, 2026.

\bibitem[Wu et~al.(2024)Wu, Jing, Cheang, Chen, Xu, Li, Liu, Li, and Kong]{wu2024gr1}
Hongtao Wu, Ya Jing, Chilam Cheang, Guangzeng Chen, Jiafeng Xu, Xinghang Li, Minghuan Liu, Hang Li, and Tao Kong.
\newblock Unleashing large-scale video generative pre-training for visual robot manipulation.
\newblock In \emph{International Conference on Learning Representations}, 2024.

\bibitem[Wu et~al.(2025{\natexlab{a}})Wu, Yang, Po, Xu, Liu, Lin, and Wetzstein]{wu2025spmem}
Tong Wu, Shuai Yang, Ryan Po, Yinghao Xu, Ziwei Liu, Dahua Lin, and Gordon Wetzstein.
\newblock Video world models with long-term spatial memory.
\newblock In \emph{Advances in Neural Information Processing Systems}, pages 49371--49393, 2025{\natexlab{a}}.

\bibitem[Wu et~al.(2025{\natexlab{b}})Wu, Tian, Swamy, and Bajcsy]{wu2025forewarn}
Yilin Wu, Ran Tian, Gokul Swamy, and Andrea Bajcsy.
\newblock {From Foresight to Forethought}: {VLM-In-the-Loop} policy steering via latent alignment.
\newblock \emph{arXiv preprint arXiv:2502.01828}, 2025{\natexlab{b}}.

\bibitem[Xiao et~al.(2026)Xiao, Meng, and Held]{xiao2026jamb}
Chuyang Xiao, Peilin Meng, and David Held.
\newblock {JAMB}: Joint {Action-Motion} diffusion for bimanual manipulation.
\newblock \emph{arXiv preprint arXiv:2609.25322}, 2026.

\bibitem[Xu et~al.(2024)Xu, Xu, Xu, Chi, Wetzstein, Veloso, and Song]{xu2024im2flow2act}
Mengda Xu, Zhenjia Xu, Yinghao Xu, Cheng Chi, Gordon Wetzstein, Manuela Veloso, and Shuran Song.
\newblock Flow as the cross-domain manipulation interface.
\newblock In \emph{Conference on Robot Learning}, 2024.

\bibitem[Yang et~al.(2024)Yang, Du, Ghasemipour, Tompson, Kaelbling, Schuurmans, and Abbeel]{yang2024unisim}
Sherry Yang, Yilun Du, Kamyar Ghasemipour, Jonathan Tompson, Leslie Kaelbling, Dale Schuurmans, and Pieter Abbeel.
\newblock Learning interactive real-world simulators.
\newblock In \emph{International Conference on Learning Representations}, 2024.

\bibitem[Ye et~al.(2026{\natexlab{a}})Ye, Wang, Ni, Huang, Zhao, Li, Li, Li, Lv, Liu, Cao, Li, Deng, Mei, Wang, Chen, Zhou, Wang, Chang, Li, Zhou, Ye, Liu, and Zhu]{ye2026gigaworldpolicy}
Angen Ye, Boyuan Wang, Chaojun Ni, Guan Huang, Guosheng Zhao, Hao Li, Hengtao Li, Jie Li, Jindi Lv, Jingyu Liu, Min Cao, Peng Li, Qiuping Deng, Wenjun Mei, Xiaofeng Wang, Xinze Chen, Xinyu Zhou, Yang Wang, Yifan Chang, Yifan Li, Yukun Zhou, Yun Ye, Zhichao Liu, and Zheng Zhu.
\newblock {GigaWorld-Policy}: An efficient action-centered world--action model.
\newblock \emph{arXiv preprint arXiv:2603.17240}, 2026{\natexlab{a}}.

\bibitem[Ye et~al.(2026{\natexlab{b}})Ye, Worobel, Xie, Li, Yu, Hong, and Choi]{ye2026pointcast}
Hantao Ye, Ross Worobel, Zhuoli Xie, Mingen Li, Houjian Yu, Youngjin Hong, and Changhyun Choi.
\newblock {PointCast}: One world model for rigid, articulated, and deformable object manipulation.
\newblock \emph{arXiv preprint arXiv:2609.28393}, 2026{\natexlab{b}}.

\bibitem[Ye et~al.(2026{\natexlab{c}})Ye, Ge, Zheng, Gao, Yu, Kurian, Indupuru, Tan, Zhu, Xiang, Malik, Lee, Liang, Ranawaka, Gu, Xu, Wang, Hu, Narayan, Bjorck, Wang, Kim, Niu, Zheng, Xie, Wu, Wang, Julian, Xu, Du, Chebotar, Reed, Kautz, Zhu, Fan, and Jang]{ye2026dreamzero}
Seonghyeon Ye, Yunhao Ge, Kaiyuan Zheng, Shenyuan Gao, Sihyun Yu, George Kurian, Suneel Indupuru, You~Liang Tan, Chuning Zhu, Jiannan Xiang, Ayaan Malik, Kyungmin Lee, William Liang, Nadun Ranawaka, Jiasheng Gu, Yinzhen Xu, Guanzhi Wang, Fengyuan Hu, Avnish Narayan, Johan Bjorck, Jing Wang, Gwanghyun Kim, Dantong Niu, Ruijie Zheng, Yuqi Xie, Jimmy Wu, Qi Wang, Ryan Julian, Danfei Xu, Yilun Du, Yevgen Chebotar, Scott Reed, Jan Kautz, Yuke Zhu, Linxi~"Jim" Fan, and Joel Jang.
\newblock World action models are zero-shot policies.
\newblock \emph{arXiv preprint arXiv:2602.15922}, 2026{\natexlab{c}}.

\bibitem[Yuan et~al.(2024)Yuan, Wen, Zhang, and Gao]{yuan2024generalflow}
Chengbo Yuan, Chuan Wen, Tong Zhang, and Yang Gao.
\newblock General flow as foundation affordance for scalable robot learning.
\newblock \emph{arXiv preprint arXiv:2401.11439}, 2024.

\bibitem[Yuan et~al.(2026)Yuan, Dong, Liu, and Zhao]{yuan2026fastwam}
Tianyuan Yuan, Zibin Dong, Yicheng Liu, and Hang Zhao.
\newblock {Fast-WAM}: Do world action models need test-time future imagination?
\newblock \emph{arXiv preprint arXiv:2603.16666}, 2026.

\bibitem[Zhang et~al.(2026{\natexlab{a}})Zhang, Li, Zhang, Yang, Luo, Li, Wang, Wang, Shao, Xu, Zhou, Shen, Jin, Xu, Ma, Liao, Lu, Shi, Wen, Zhao, Tang, Wang, Li, Zhu, Cheng, Xue, Zhu, Shen, and Xu]{robbyant2026lingbotva2}
Qihang Zhang, Lin Li, Luyao Zhang, Shuai Yang, Yiming Luo, Shuaiting Li, Ruilin Wang, Junke Wang, Jiahao Shao, Gangwei Xu, Jiaming Zhou, Yishu Shen, Yudong Jin, Fangyi Xu, Shuailei Ma, Jiaqi Liao, Guanxing Lu, Zifan Shi, Yongkun Wen, Yujie Zhao, Weixuan Tang, Xinyang Wang, Chaojian Li, Jiapeng Zhu, Ka~Leong Cheng, Nan Xue, Xing Zhu, Yujun Shen, and Yinghao Xu.
\newblock Native video-action pretraining for generalizable robot control.
\newblock LingBot-VA 2.0 technical report, Robbyant, 2026{\natexlab{a}}.
\newblock Linked from https://technology.robbyant.com/lingbot-va-v2.

\bibitem[Zhang et~al.(2026{\natexlab{b}})Zhang, Huang, Chang, Su, Zhou, Xu, Chen, Zhou, Wang, Zhang, Wei, Li, Deng, Li, Chen, and Li]{zhang2026waa}
Yehang Zhang, Haojian Huang, Yifan Chang, Jianchong Su, Bohan Zhou, Yingjie Xu, Wosong Chen, Tianhao Zhou, Chenxu Wang, Tianyi Zhang, Yangkai Wei, Wenqian Li, Shiyuan Deng, Yinchuan Li, Ying-Cong Chen, and Zexi Li.
\newblock {World Action Agent}: Harnessing {VLMs} for robot manipulation via world action rehearsal.
\newblock \emph{arXiv preprint arXiv:2609.29964}, 2026{\natexlab{b}}.

\bibitem[Zhen et~al.(2025)Zhen, Sun, Zhang, Li, Zhou, Du, and Gan]{zhen2025tesseract}
Haoyu Zhen, Qiao Sun, Hongxin Zhang, Junyan Li, Siyuan Zhou, Yilun Du, and Chuang Gan.
\newblock {TesserAct}: Learning {4D} embodied world models.
\newblock \emph{arXiv preprint arXiv:2504.20995}, 2025.

\bibitem[Zhi et~al.(2025)Zhi, Chen, Zhou, Dong, Wu, Han, and Tan]{zhi20253dflowaction}
Hongyan Zhi, Peihao Chen, Siyuan Zhou, Yubo Dong, Quanxi Wu, Lei Han, and Mingkui Tan.
\newblock {3DFlowAction}: Learning cross-embodiment manipulation from {3D} flow world model.
\newblock \emph{arXiv preprint arXiv:2506.06199}, 2025.

\bibitem[Zhou et~al.(2025)Zhou, Pan, LeCun, and Pinto]{zhou2024dinowm}
Gaoyue Zhou, Hengkai Pan, Yann LeCun, and Lerrel Pinto.
\newblock {DINO-WM}: World models on pre-trained visual features enable zero-shot planning.
\newblock In \emph{International Conference on Machine Learning}, 2025.

\bibitem[Zhu et~al.(2025)Zhu, Yu, Feng, Burchfiel, Shah, and Gupta]{zhu2025uwm}
Chuning Zhu, Raymond Yu, Siyuan Feng, Benjamin Burchfiel, Paarth Shah, and Abhishek Gupta.
\newblock {Unified World Models}: Coupling video and action diffusion for pretraining on large robotic datasets.
\newblock \emph{arXiv preprint arXiv:2504.02792}, 2025.

\end{thebibliography}
}

\clearpage
\setcounter{page}{1}
\maketitlesupplementary
\appendix

\section{Agent steering details}
\label{sec:suppl:agent}
\begin{figure*}[t]
\begin{minipage}{\linewidth}
\scriptsize
\textbf{Part 1: memory} (at the start, and when a substep is completed)
\begin{verbatim}
You supervise a robot world model at the TASK level ({task}).
Scene: {scene description}.  World frame: x toward the front camera, y to the right, z up; mm.
The full subtask list (from expert demos), in order:  S1 ... Sn
Images:
- demo database: one expert keyframe (front | wrist camera) and point cloud per step S1..Sn.
- CURRENT STATE: the OBSERVED points at t0 (front projection + top view).

1. Identify the objects in the point cloud and name them: for each object, give the region of points it
   corresponds to.
2. Which step S1..Sn should the robot be doing now, i.e. the FIRST step of the list that is not finished yet
   (judge what is finished from CURRENT STATE)? If the current subtask is complete, update the memory to the next
   subtask; if not, state the subtask the memory should hold. Give the object it concerns and the target where
   that object should go, and list the objects that are already completed.
3. Design the triggers for this subtask: the conditions under which you should be called again. For each trigger,
   give the object it watches and what it is measured against (the target, the hand, or the completed objects).
   "Substep completed" is mandatory. Other examples: stalled progress, premature release, completed object,
   unfinished operation, wrong object; you may define others.
Reply with ONLY one JSON object:
{"objects": {"<name>": "<region of the point cloud>", ...},
 "step": <int>, "object": "...", "target": "...", "completed": ["<object>", ...],
 "triggers": [{"trigger": "...", "object": "...", "against": "..."}, ...]}
\end{verbatim}
\textbf{Part 2: direction} (when a trigger fires)
\begin{verbatim}
[task, scene, subtask list and demo database as above]
- CURRENT STATE: the OBSERVED points at t0 (front projection + top view).
- PREDICTION of the world model for the next 32 steps (3.2 s): the predicted points and the predicted hand path
  (front projection + top view). The prediction can be optimistic: trust CURRENT STATE for what is done.
MEMORY: {objects, step, object, target, completed};  TRIGGER that fired: {trigger, object}

1. Is the predicted plan on track for the current step (heading the right way, toward the right object, making
   progress like the demo keyframe and point cloud)? Plans that hover, re-grab an already completed object, go to
   the wrong object, release an object far from its target, or skip a step are OFF track.
2. If off track, give ONE high-level direction to fix it. Examples: grasp an object, carry it to its target,
   insert it, screw it, push it, or release it; you are welcome to propose another direction.
Reply with ONLY one JSON object:
{"on_track": true|false, "direction": "...", "reason": "<one sentence>"}
\end{verbatim}
\textbf{Part 3: point edit} (when the plan is off track)
\begin{verbatim}
[inputs as in Part 2, with the direction given there]
Directly edit the predicted point cloud so that it follows the direction: move the points of the object so that it
ends at its target, in line with the other objects in the scene. You do not have to write out
every point: you may use the object map in MEMORY to work on a reduced set of points for each object, in whatever
way suits the edit; the same map carries the edit to all of the object's points.
Reply with ONLY one JSON object:
{"edit": {"points": [[x, y, z, t], ...]}}
\end{verbatim}
\end{minipage}
\caption{\textbf{Agent prompt} (abridged), with its three parts. Fields in braces are filled at each call.}
\label{fig:prompt}
\end{figure*}

\Cref{alg:steer} summarizes one replanning round.

\begin{algorithm}[h]
  \caption{Agent steering (one replanning round)}
  \label{alg:steer}
  \footnotesize
  \begin{algorithmic}[1]
    \Require history $H$, observation at $t_0$, memory $M$, triggers $C$
    \If{first round}
      \State $M \gets \mathrm{SetupMemory}(I_{t_0}, P_{t_0}, \text{demo substeps})$
      \State $C \gets \mathrm{SetupTriggers}(M)$
    \EndIf
    \State $(V, Z) \gets$ sample future video and point latents given $H$
    \State $X \gets \mathrm{Dec}(Z)$ \Comment{predicted metric trajectories}
    \If{a trigger in $C$ holds for $(M, P_{t_0}, X)$}
      \If{substep completed}
        \State $M \gets \mathrm{UpdateMemory}(M)$
        \State $C \gets \mathrm{SetupTriggers}(M)$
      \Else
        \State $X^{e} \gets \mathrm{Agent}(I_{t_0}, X, M, \text{demo substeps})$
        \State $(V, Z) \gets \mathrm{Regen}(H, X^{e}, \tau)$
      \EndIf
    \EndIf
    \State execute the first $k$ actions of $g_\psi(Z)$
  \end{algorithmic}
\end{algorithm}

\paragraph{Memory.}
Claude Opus 5.5 is called at the start to set up a memory.
The memory holds Claude's own object labels for the point cloud, which is otherwise unlabeled, together with the current substep and the objects judged completed in the scene.
It ties spatial meaning to regions of the point cloud, such as which points form an object and where it should be placed, so that code can check conditions against it.

\paragraph{Triggers.}
A full call is slow and costs many tokens, so after the first one it is made only when a trigger fires.
This latency and token cost are the reason for the trigger system: calling the agent at every round takes about ten times as many calls and, as the ablations in \cref{sec:suppl:ablation} show, does not give better results (\cref{tab:calls,tab:time}).
The triggers are designed by the agent itself: every time it sets up or updates the memory, Claude writes the conditions for the current substep, each with the object it watches and what it is measured against.
Code then checks these conditions at every round against the memory, the observed points and the predicted plan, without simulator state.
\Cref{tab:triggers} lists typical triggers.
One trigger is mandatory: the completion of the substep, so that Claude can set the memory, and with it new triggers, for the next one.

\begin{table}[h]
  \centering
  \footnotesize
  \setlength{\tabcolsep}{3pt}
  \begin{tabular}{@{}p{0.27\linewidth}p{0.69\linewidth}@{}}
    \toprule
    Trigger & Condition \\
    \midrule
    Substep completed (mandatory) & The current substep is judged complete; the agent sets the memory and the triggers of the next one. \\
    Stalled progress & The current substep stays unchanged and the plan does not move toward its object. \\
    Premature release & The plan releases a held object away from its target. \\
    Completed object & The plan moves the hand to an object that is already completed. \\
    Unfinished operation & An object is close to its target but not completed, and the plan moves the hand away. \\
    Wrong object & The plan moves an object other than that of the current substep. \\
    \bottomrule
  \end{tabular}
  \caption{\textbf{Typical agent triggers}, designed by the agent for each substep.}
  \label{tab:triggers}
\end{table}

\paragraph{Agent input and output.}
At a call, the agent receives the current camera image, the observed points and the predicted point trajectories in metric world coordinates,
and keyframes and point clouds of the task's substeps taken from the demonstrations.
It first answers with an overall goal: the current substep, whether the plan is on track, and, if it is not, one general direction for an object,
such as moving to a grasp, carrying or inserting it to a target, screwing, pushing, or rotating.
It then proceeds to a specific edit.
In the figures, we write a direction in a code-like form, such as \texttt{carry\_to(leg)}; this is only a compact description of its objective for visualization.

\paragraph{From direction to point edit.}
The agent edits the predicted point trajectories directly through its direction.
Claude modifies the prediction so that the robot's hand and the object it holds line up with the target and the other objects in the scene, at the place where it wants to go;
the target is taken from the observed points.
The edit is therefore expressed in the same metric points that the model predicts.

\paragraph{Regeneration.}
The edited trajectories are encoded back into point tokens and re-noised to $\tau{=}0.5$.
The world model then denoises them, given the observed history, and regenerates the future video and point plan around the edit.
The actions are decoded from the regenerated point latent.

\section{Agent prompt}
\label{sec:suppl:prompt}
\Cref{fig:prompt} shows the single agent prompt, abridged, with its three parts.
The \emph{memory} part is used at the start and whenever a substep is completed: the agent identifies the objects in the point cloud, sets the substep the robot should be doing, and designs the triggers for it, each with the object it watches.
The \emph{direction} part is used when a trigger fires: the agent judges the predicted plan and gives a high-level direction.
In the \emph{point edit} part, the agent directly edits the predicted point cloud so that it follows this direction.
To save tokens, the agent may use the object memory to work on a reduced set of points for each object; the memory's map from objects to regions of the point cloud then carries the edit to all points.

\section{World model architecture}
\label{sec:suppl:arch}
\begin{figure*}[t]
  \centering
  \includegraphics[width=\linewidth]{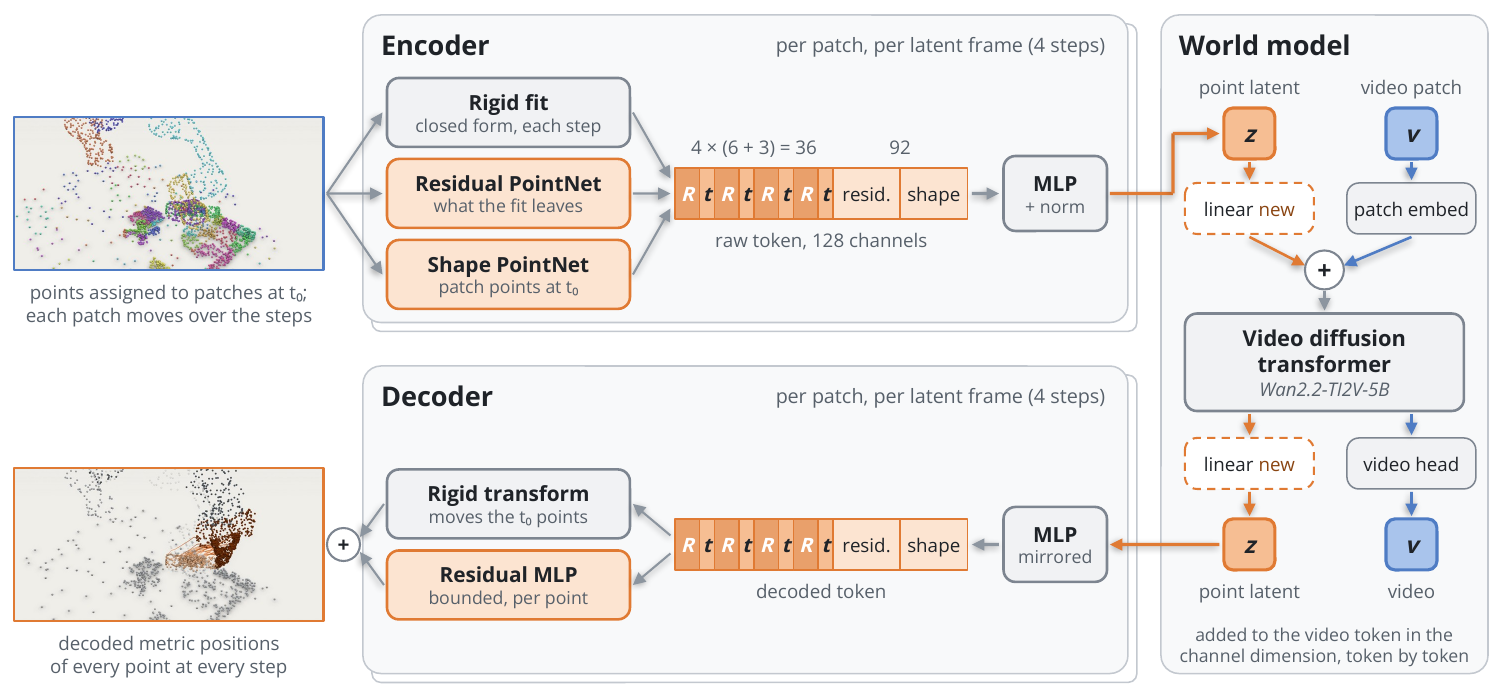}
  \caption{\textbf{Point autoencoder and its integration with the world model.}
  Encoder: for each patch and latent frame, a closed-form rigid fit at each of the four steps and two PointNets form the raw token, which an MLP and a normalization map to the latent $z$.
  World model: a new linear layer maps $z$ to the transformer width and adds it to the video patch embedding of the same token; a second new linear layer reads it back out next to the video head.
  Decoder: mirrors the encoder and returns the metric positions of every point.}
  \label{fig:archdetail}
\end{figure*}

\Cref{fig:archdetail} gives the details of the point autoencoder and of how its latent enters the world model.

\paragraph{Tokens.}
The points are assigned to patches once, from the observation at $t_0$.
This assignment is fixed, but the patches are not: each patch moves with its points, and its token records where it goes at every later step.
The scene is split into patches that are denser near the gripper.
We use 96 tokens per frame on FurnitureBench (26 for the robot, 70 for the scene) and 144 on RoboCasa365 (24 for the robot, 120 for the scene).

\paragraph{Token layout.}
A latent frame covers four control steps.
For each of them, the encoder fits the rigid motion of the patch from $t_0$ in closed form and writes it as a 6D rotation and a translation, 36 channels in total.
Two PointNets add a residual code and a shape code in the remaining 92 channels.
A two-layer MLP per token, followed by a normalization to unit scale, maps this 128-channel token to the latent; the decoder mirrors it.
The autoencoder is trained with a point reconstruction loss, balanced over gripper, robot, static and moving points, on the clean latent and on the latent with added Gaussian noise.

\paragraph{Causal encoding.}
Every operation of the encoder and the decoder acts on one token and one latent frame.
A token therefore depends only on the points assigned to its patch at $t_0$ and on where they are in the steps of its own frame, never on later frames.
History frames, partial plans and full plans are all encoded in the same way, and an edit to some tokens leaves all other tokens exactly unchanged.

\paragraph{Channel stacking.}
The point latent enters the world model through the channel dimension (\cref{fig:archdetail}, right):
a new linear layer maps it to the width of the transformer and adds it to the video patch embedding of the same token (\cref{eq:stack}), and a second one reads it back out.
The sequence length and the pretrained position encoding are unchanged, and the model relates image locations to 3D regions through attention.

\paragraph{Action decoder.}
The action decoder $g_\psi$ reads only point latents: those of the last history frame, the current frame, and the eight future frames.
A small convolutional stem turns the point tokens of each frame into one feature, and a six-layer transformer of width 384 relates the ten frame features.
For each future frame, an MLP on the features of that frame and of the frame before it outputs the actions of its four control steps:
the changes in end-effector position and rotation and the gripper command, and on RoboCasa365 also the base command.
The decoder is trained during the training of the world model, with a regression loss on the position and rotation changes, taken per step and summed over the first 4, 8, 16 and 32 steps, and a classification loss on the gripper.
Its inputs are detached, so the action loss does not change the world model.
The future latents it is trained on are either the encoded true future or the world model's own denoised estimate, so that the decoder also sees predicted plans.

\section{Point clouds}
\label{sec:suppl:points}
In both simulation benchmarks, we use surface point clouds of the objects and the scene, as an ideal depth sensor would provide, in training and at test time,
and the robot's points come from forward kinematics.
No object identity, pose or semantic label is passed to the model.
We use 4,096 points per frame on FurnitureBench and 16,384 on RoboCasa365.

\section{Hyperparameters}
\label{sec:suppl:hparams}

\Cref{tab:hparams} lists the training and test-time settings of the two models.

\begin{table}[h]
  \centering
  \footnotesize
  \setlength{\tabcolsep}{3pt}
  \begin{tabular}{@{}lcc@{}}
    \toprule
    & FurnitureBench & RoboCasa365 \\
    \midrule
    Initialization & \multicolumn{2}{c}{Wan2.2-TI2V-5B} \\
    Optimizer & \multicolumn{2}{c}{AdamW, lr $10^{-4}$, wd 0.01} \\
    Learning-rate schedule & \multicolumn{2}{c}{500 warm-up steps, cosine to 1\%} \\
    Batch size & \multicolumn{2}{c}{64 (8 GPUs)} \\
    Precision, gradient clip & \multicolumn{2}{c}{bf16, 1.0} \\
    EMA decay & \multicolumn{2}{c}{0.999} \\
    Training steps & 100K & 300K \\
    Points per frame & 4,096 & 16,384 \\
    Point tokens per frame & 96 & 144 \\
    History / future (steps, 10\,Hz) & \multicolumn{2}{c}{16 / 32} \\
    Future points: generated / prefix / full & \multicolumn{2}{c}{0.8 / 0.1 / 0.1} \\
    Point loss weight & \multicolumn{2}{c}{1.5} \\
    \midrule
    Sampler steps (closed loop) & \multicolumn{2}{c}{10} \\
    Executed steps per plan & 8 & 16 \\
    Re-noising level $\tau$ & \multicolumn{2}{c}{0.5} \\
    Agent & \multicolumn{2}{c}{Claude Opus 5.5} \\
    \bottomrule
  \end{tabular}
  \caption{\textbf{Hyperparameters} of the world model and agent steering.}
  \label{tab:hparams}
\end{table}

\section{Baselines}
\label{sec:suppl:baselines}
We fully fine-tune $\pi_{0.5}$ and LingBot-VA from their released weights on the 4,463 FurnitureBench demonstrations with the same task prompts,
following each method's official LIBERO recipe, with a global batch of 32 for 50K steps.
$\pi_{0.5}$ uses a peak learning rate of $5\times10^{-5}$ with 10K warm-up steps, 224-pixel inputs and action chunks of 10, of which 5 are executed;
LingBot-VA uses a learning rate of $10^{-5}$, $128\times128$ inputs per camera and action chunks of 16.
Both are evaluated with the same initial states, step budgets and success check as our method.

\section{Agent ablation settings}
\label{sec:suppl:ablation}
All variants in \cref{fig:agent} use the same world model, agent and trials, and differ only in how the agent acts on the prediction.
\emph{Best-of-10} samples ten predictions from the world model, and the agent chooses the best one at every round based on the substep goal images; it is executed without an edit.
\emph{Image space} follows the same process as our method but without the point representation:
the agent sees only the images and must read the next step from them, and in the final step it outputs the corrected actions directly.
Claude is called at every replanning round (every 8 control steps) to check the triggers in image space instead of the point cloud space.
\emph{Edit, no regeneration} applies the agent's point edit and decodes the actions from the edited plan, without regenerating it with the world model.

\paragraph{Inference cost.}
\Cref{tab:calls} gives the additional inference cost of each variant as the number of agent calls.
The two variants that call the agent at every round need over 200 calls per episode, while the triggers on the point plan reduce this to fewer than 30;
regenerating the edited plan needs the fewest calls.

\begin{table}[h]
  \centering
  \footnotesize
  \setlength{\tabcolsep}{6pt}
  \begin{tabular}{@{}lc@{}}
    \toprule
    Variant & Agent calls per episode \\
    \midrule
    Image space (video $\to$ actions) & 210.6 \\
    Best-of-10 generations            & 230.4 \\
    Edit, no regeneration             & 26.9 \\
    Edit + regenerate (ours)          & 22.3 \\
    \bottomrule
  \end{tabular}
  \caption{\textbf{Agent calls.} Mean number of agent calls over a full episode for each variant of the agent ablation.}
  \label{tab:calls}
\end{table}

\Cref{tab:time} gives the time of one call of each component.
One agent call takes about as long as two to three generations of the world model, which is why the agent is consulted only when a trigger fires.

\begin{table}[h]
  \centering
  \footnotesize
  \setlength{\tabcolsep}{6pt}
  \begin{tabular}{@{}lc@{}}
    \toprule
    Component & Time per call (s) \\
    \midrule
    World model generation (10 sampler steps) & 1.6 \\
    Action decoding                           & $<$0.05 \\
    Agent call                                & 4.1 \\
    \bottomrule
  \end{tabular}
  \caption{\textbf{Time per call}, measured on one L40S GPU.}
  \label{tab:time}
\end{table}

\section{Real-world data}
\label{sec:suppl:real}
This section describes the real-world data and model behind the evaluation in the main paper (\cref{tab:real} and the last row of \cref{fig:qual}).
The data are 52 teleoperated episodes on a bimanual robot, less than 20 minutes in total.
Four cameras (top, side and two wrist cameras) are recorded at 30\,fps and used at 10\,Hz, at $256\times192$ pixels each.
The point clouds are sampled from the depth images of the depth cameras, and we use SAM~2~\cite{ravi2024sam2} to identify the objects and track their points over time; robot points come from forward kinematics.
We hold out five sweeping episodes for evaluation, which gives 1,797 training and 175 held-out windows.
The model is initialized from Wan2.2-TI2V-5B and trained for 10K steps at batch size 16 on 8 GPUs,
with AdamW, a learning rate of $10^{-4}$, 500 warm-up steps and a cosine schedule.
The four camera images are placed side by side as one $1024\times192$ input, and the history and future lengths are those of the simulation models (16 and 32 control steps at 10\,Hz).

\section{Real-world closed-loop evaluation}
\label{sec:suppl:real_cl}
In addition to the evaluation on held-out data, we evaluate the world model closed loop on the bimanual robot, without the agent.
The model for this closed-loop evaluation is trained separately from the one in \cref{sec:suppl:real}, on more data:
134 teleoperated episodes, about 32 minutes in total, of which 13 episodes are held out.
It is initialized from Wan2.2-TI2V-5B and trained for 30K steps at batch size 64 on 8 GPUs.
This model uses no history: its point input is the raw point cloud of the current frame, which needs no tracking of past frames.
The cameras, image size, control rate and future length are those of \cref{sec:suppl:real}.
The robot executes the actions that the action decoder outputs from the generated point latent.

\begin{figure}[h]
  \centering
  \includegraphics[width=\linewidth]{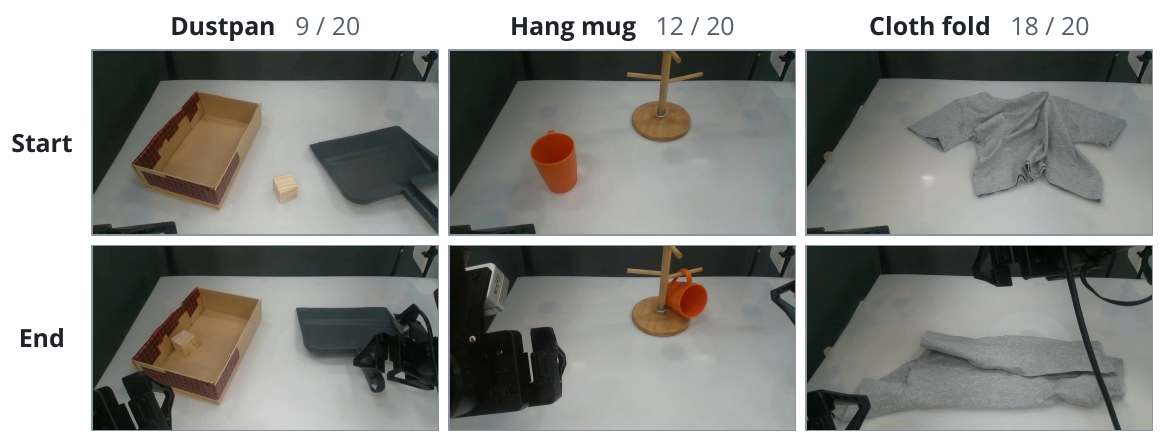}
  \caption{\textbf{Real-world tasks.} Start and end configurations of one successful trial per task, from the top camera, with the number of successful trials out of 20.}
  \label{fig:real_cl}
\end{figure}

\begin{table}[h]
  \centering
  \footnotesize
  \setlength{\tabcolsep}{6pt}
  \begin{tabular}{@{}lccc@{}}
    \toprule
    & Dustpan & Hang mug & Cloth fold \\
    \midrule
    Success rate (\%) & 45 & 60 & 90 \\
    \bottomrule
  \end{tabular}
  \caption{\textbf{Real-world closed-loop success.} 20 trials per task with the world model alone, without the agent.}
  \label{tab:real_cl}
\end{table}

We evaluate three tasks with 20 trials each (\cref{fig:real_cl}).
In \emph{Dustpan}, the left arm puts a cube into the dustpan and the right arm tips the dustpan into a box.
In \emph{Hang mug}, the robot hangs a mug on a rack.
In \emph{Cloth fold}, the robot folds a T-shirt lying flat on the table.
\Cref{tab:real_cl} reports the success rates.

\end{document}